\documentclass{article}

\usepackage[utf8]{inputenc}
\usepackage[T1]{fontenc}
\usepackage{microtype}
\usepackage{graphicx}
\usepackage{booktabs}
\usepackage{tabularx}
\usepackage{multirow}
\usepackage{amsfonts}
\usepackage{amsmath}
\usepackage{nicefrac}
\usepackage{flafter}
\usepackage{xcolor}
\usepackage{listings}
\usepackage{enumitem}
\usepackage{hyperref}
\usepackage[preprint]{icml2027}
\usepackage{algorithm}
\newcolumntype{C}{>{\centering\arraybackslash}X}
\newlist{algo}{enumerate}{1}
\setlist[algo]{label=\footnotesize\arabic*:,leftmargin=2.2em,nosep,itemsep=1pt,font=\ttfamily}

\makeatletter
\renewcommand{\ICML@preprint}{\textit{Preprint.}}
\newcommand{\preprintcorrespondence}[1]{\gdef\icmlcorrespondingauthor@text{#1}}
\makeatother
\hypersetup{pdfsubject={Preprint}}

\icmltitlerunning{LLM-Guided Development of a MIP Solver}

\begin{document}
\twocolumn[
\icmltitle{Enabling LLM-Guided Algorithm Development in a Production MIP Solver}
\icmlsetsymbol{intern}{*}
\icmlsetsymbol{corresponding}{\ensuremath{\dagger}}
\begin{icmlauthorlist}
  \icmlauthor{Yuan Chiang}{tsinghua,intern}
  \icmlauthor{Qianlong Wang}{baidu}
  \icmlauthor{Annan Li}{baidu}
  \icmlauthor{Jianmin Wu}{baidu}
  \icmlauthor{Dawei Yin}{baidu}
  \icmlauthor{Dou Shen}{baidu,corresponding}
  \icmlauthor{Wenhui Fan}{tsinghua,corresponding}
\end{icmlauthorlist}
\icmlaffiliation{tsinghua}{Tsinghua University}
\icmlaffiliation{baidu}{Famou Agent Team, Baidu AI Cloud}
\preprintcorrespondence{Dou Shen and Wenhui Fan}
\vspace{8pt}
]
\printAffiliationsAndNotice{\textsuperscript{*}Work done during an internship at Famou Agent Team, Baidu AI Cloud.\space}

\begin{abstract}
Automating the development of mixed-integer programming (MIP) solvers
requires revising interacting search rules that are often intertwined
with solver state management. We present a framework for large language
models (LLMs) to iteratively improve these rules and implement it in
HiGHS. We expose eight decisions across branching, node selection and
cut management as replaceable C\texttt{++} functions that execute without
model inference at solve time. A four-stage curriculum progressively
expands the search space by introducing new decisions, exposing additional
solver state and revisiting interacting rules jointly. End-to-end solver
performance determines which programs advance, while the LLM receives
measurements of tree size and LP work per node as feedback. On the
240-instance MIPLIB~2017 benchmark, a single set of evolved rules
outperforms unmodified HiGHS at all five solver seeds, reducing the
shifted geometric mean of capped solve times by 4.88\% and solving
4.6 more instances per seed on average. On the 104 instances outside
the fitness set, the mean reduction is 6.30\%. From our experience
with HiGHS, we identify three key elements for adapting the framework
to other systems: editable decision points, access to local and shared
state, and system-level evaluation criteria.
\end{abstract}

\section{Introduction}
\label{sec:intro}

Mixed-integer programming (MIP) is widely used in production planning, scheduling
and network design \citep{gleixner2021miplib}. Even with a good feasible solution
in hand, proving optimality can require exploring an exponentially large search tree.
Over decades of development, MIP solvers have grown into complex systems that
combine presolving, linear programming (LP), cutting planes, branching and primal
heuristics \citep{achterberg2013progress}. Much of their performance comes from
repeated experimentation by domain experts who design new rules, integrate them
with existing algorithms and analyse benchmark results to guide the next revision.

Automated algorithm configuration uses benchmark evaluations to
optimise combinations of solver parameters
\citep{hutter2010mip,lindauer2022smac3}. Machine learning methods can guide branching or cut selection
by evaluating a trained model during search \citep{khalil2016branching,paulus2022cut}.
In automated heuristic design, evolutionary frameworks such as FunSearch and EoH
use large language models (LLMs) to generate heuristic programs and refine them
based on execution results \citep{romeraparedes2024funsearch,liu2024eoh}.
Applying these frameworks to a production MIP solver requires a way to
revise its internal rules and measure how each revision affects the solver as a whole.

We study how to automate this cycle of design, implementation and evaluation.
A central difficulty is that the routines implementing a decision often also
maintain the solver state on which it depends. Revising the rule independently
requires separating decision logic from state management. The inputs available
at each decision point also constrain which strategies a rule can express.
An interface for evolving these rules must therefore expose relevant instance
characteristics and dynamic search information.

The rules also interact throughout the search. New cuts alter the LP relaxation 
from which branching candidates are drawn. Branching in turn determines which 
subproblems reach subsequent rounds of cut generation. A branching rule selected 
under one cut generation strategy may therefore need to be revisited when that strategy changes.
This interaction motivates separate stages for introducing new rules and refining them jointly with existing ones.

Candidate evaluation must support both selection and refinement.
Full evaluations on difficult instances are costly, and run-to-run
variability complicates performance comparisons
\citep{lodi2013variability}. When two candidates reach the same
time limit, their capped solve times coincide regardless of their
progress in tightening the dual bound. Even for completed runs,
aggregate solve times alone cannot distinguish a reduction in tree
size from a reduction in computational effort per node.

We propose a framework for LLM-guided algorithm development in production
MIP solvers. It exposes internal decisions as editable functions, coordinates
the evolution of interacting rules and feeds solver measurements back to the LLM.
We implement the framework in HiGHS \citep{huangfu2018highs}, the default MIP
solver in MATLAB since R2024a \citep{highs2026interfaces}, and evaluate it on
MIPLIB~2017. An LLM agent analyses solver code, execution profiles and pilot
results to select eight decision points and prepare guidance for each stage.
The evolved rules execute as native code without model inference at solve time.
Our contributions are as follows.

\begin{itemize}[leftmargin=*,nosep,itemsep=2pt]
  \item We redesign HiGHS to support LLM-guided evolution of decision rules across branching,
  node selection and cut management. Our extensible C\texttt{++} interface decouples decision logic
  from state management and accommodates new decision points without requiring modifications
  to previously evolved rules.
  \item We introduce an incremental curriculum that progressively expands the search space and
  enables joint refinement of interdependent rules. The evaluator ranks candidates by
  solve performance and provides the LLM with tree size and LP work measurements
  for subsequent revisions.
  \item Empirical results show that the framework discovers rules that reduce solve time
  and solve more instances at every tested seed. In seed-0 comparisons, the staged program
  outperforms both joint-search alternatives on the full benchmark. Analysis of the evolved
  rules shows that ranking rules by tree size alone can miss faster policies.
  The solver can process more nodes in less time by reducing LP work per node,
  particularly in strong branching.
\end{itemize}

The eight decision functions tested in HiGHS (Table~\ref{tab:blocks}) suggest where
to begin in other MIP solvers. More generally, the search space for algorithm
evolution depends on which decisions can change and what information each
can use. A curriculum can expand both as rules interact. Paired comparisons
and validation across seeds help control for solver variability.

\section{Related Work}
\label{sec:related}

\textbf{Configuration and learning in MIP.} Algorithm configurators optimise
settings within the options a solver exposes, either across a benchmark set
\citep{hutter2010mip,hutter2011smac,lopezibanez2016irace,hutter2009paramils}
or for clusters of similar instances \citep{kadioglu2010isac}. Machine
learning can adapt the decisions themselves to the current search state
\citep{bengio2021ml4co,scavuzzo2024mlbnb}. Learned policies score branching
candidates \citep{khalil2016branching}, compare open nodes
\citep{he2014learning,labassi2022node} and select cuts
\citep{tang2020rlcut,paulus2022cut,turner2023adaptive}. Policies based on trained
predictors can incur inference costs within the search. Evolving native code
lets the framework change the logic of a rule and use search state at solve
time without model inference.

\textbf{Program evolution.} Genetic improvement searches over edits to existing
software \citep{langdon2015optimizing,petke2018gi}, while hyper-heuristics
select or generate heuristics \citep{burke2013hyperheuristics}. FunSearch and
AlphaEvolve select programs for further LLM revisions using execution scores
\citep{romeraparedes2024funsearch,novikov2025alphaevolve}. EoH evolves descriptions
alongside code \citep{liu2024eoh}, and ReEvo uses comparisons between candidates
to guide the next revision \citep{ye2024reevo}. ShinkaEvolve uses code novelty
to avoid spending evaluations on similar proposals \citep{lange2025shinka}.
In MIP, similar solve times
can conceal different changes in search behaviour. Our evaluator reports
tree size and LP work to the LLM alongside the score used for selection.

\textbf{LLMs in solver development.} In SAT, AutoModSAT refactors solver
heuristics into functions that LLMs can revise independently
\citep{sun2026automodsat}, and AESAT evolves heuristics within a working solver
\citep{luo2026aesat}.
In MIP, SCIP and PySCIPOpt provide interfaces for replacing solver components
\citep{achterberg2009scip,maher2016pyscipopt}. MILP-Evo uses these interfaces to
jointly evolve cut selection and branching with end-to-end solver feedback
\citep{nie2026milpevo}. Evo-B\&B uses decision traces to preserve diversity when
evolving branching and node selection \citep{chen2026evobb}. Jolly-MILP shows
that coordinating presolving, cut selection and branching can yield gains that
only emerge when the evolved components run together \citep{guo2026jolly}.
These MIP studies show how to search over interacting policies when the
components can already be replaced. In HiGHS, many decision rules are embedded
in routines that also maintain search state. To support iterative evolution,
we extract these rules into replaceable C\texttt{++} functions and pass the
relevant instance features and search state at their call sites. The interface
lets the curriculum expand the set of editable decisions and their inputs while
retaining previously evolved rules.

\section{An Evolvable Solver Interface for HiGHS}
\label{sec:method}
\label{sec:formulation}

\begin{figure*}[t]
  \centering
  \includegraphics[width=\textwidth]{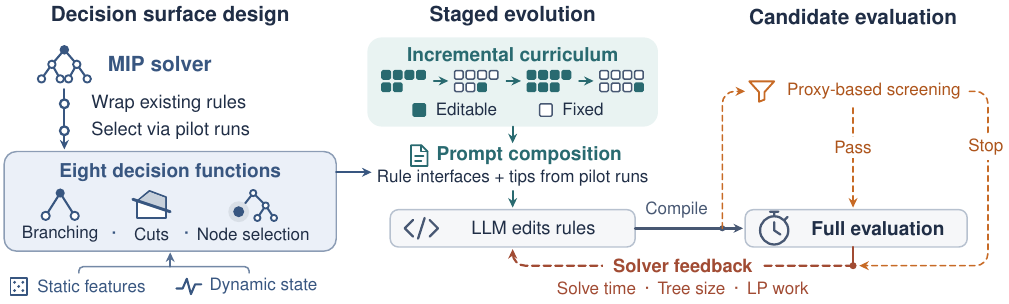}
  \caption{LLM-guided evolution of a MIP solver. The curriculum progressively opens decision functions and
  gives selected rules access to dynamic search state alongside static instance features. Each group of squares
  represents one stage. Prompts for subsequent revisions include solver measurements.}
  \label{fig:overview}
\end{figure*}

The LLM agent used the HiGHS code, execution profiles and pilot results to select eight decision points
(Figure~\ref{fig:overview}, Table~\ref{tab:blocks}). In particular, varying
cut generation strength changed dual-bound progress across instances, motivating
its inclusion alongside cut selection (Appendix~\ref{app:carving}).

\begin{table*}[t]
  \centering\footnotesize
  \setlength{\tabcolsep}{3pt}
  \caption{Decision functions in the HiGHS interface. ``Native inputs'' are the quantities
used by the stock code at each decision point; every function can also read the
static features in Table~\ref{tab:features}, while F, G, and H additionally
read dynamic features. $\mathrm{pc}^{\pm}$, $\mathrm{inf}^{\pm}$,
$\mathrm{cut}^{\pm}$ denote up/down pseudocosts, inference and cutoff counts,
respectively; $\underline z_v$ and $\hat z_v$ denote the lower bound and
objective estimate of node $v$.}
  \label{tab:blocks}
  \begin{tabular}{@{}clp{3.0cm}p{4.2cm}p{2.6cm}@{}}
    \toprule
    & Decision & Native inputs & Output and its use & Default rule ($\theta_0$) \\
    \midrule
    A & branching score & $\mathrm{pc}^{\pm}$, $\mathrm{inf}^{\pm}$, $\mathrm{cut}^{\pm}$, conflict scores & $\mathbb{R}$; ranks candidates before reliability branching & product of normalised terms \\
    B & open-node priority & $\underline z_v$, $\hat z_v$ & $\mathbb{R}$; best-estimate heap key, smallest first & $\tfrac12\underline z_v+\tfrac12\hat z_v$ \\
    C & cut-selection score & violation $v$, active nonzeros $n_a$, norm $\|r\|$ & $\mathbb{R}$; efficacious cuts of a round ranked by score & $v/(n_a\|r\|)$ \\
    D & root separation rounds & root estimate $\ell$ of $\log_2$ tree size & $\mathbb{R}_{\ge0}$; $\lfloor\cdot\rfloor$ caps the number of root rounds & $2\sqrt{\ell}$ \\
    E & cut diversity threshold & number of candidate cuts & $[0,1]$; maximum parallelism of a cut to those already selected & $0.1$ \\
    F & strong-branching budget & (dynamic state) & $\mathbb{R}_{\ge0}$; multiplies the LP-iteration allowance & $1$ \\
    G & CMIR strength & (dynamic state) & $(\gamma,e)$; $\gamma$ scales the efficacy threshold, $e$ adds divisor-scan steps & $(1,0)$ \\
    H & child-selection rule & node-local signals, dynamic state & rule identifier in $\{0,\dots,8\}$ for this node & $0$ (construction-time rule) \\
    \bottomrule
  \end{tabular}
\end{table*}

\subsection{Replaceable Decision Functions}
\label{sec:blocks}

In HiGHS v1.14.0, the pseudocost method \texttt{getScore} combines estimates of
the effect of branching up and down with inference and cutoff counts
\citep{achterberg2005branching}. We move the expression into the default body of
\texttt{branch\_score}. The call site passes a read-only context and ranks candidates by the returned score. The model can revise how these signals interact independently of the code that maintains the pseudocost tables.

Each
$f_X\colon\mathcal C_X\to\mathcal Y_X$ maps its local context to an output consumed by the
existing solver. For $X\in\mathcal B=\{A,\ldots,H\}$, let $\Pi_X$ denote the allowed
deterministic C\texttt{++} bodies. A body reads only its argument, has no persistent state
and performs no I/O. A program $\theta\in\Pi=\prod_X\Pi_X$ specifies all eight bodies, and
$S_\theta$ denotes the compiled solver. We distinguish unmodified HiGHS (\emph{stock}) from
$S_{\theta_0}$, which calls the default bodies through the new interfaces.

Beyond scoring, F scales the strong-branching LP budget, while H selects a
child rule at each node, a choice previously fixed at construction. The same calls apply in
heuristic sub-MIPs. The solver retains control of cut validity, bound propagation and
pruning.

\subsection{State Access, Observation and Execution}
\label{sec:features}

\textbf{Rule inputs.} After presolve, HiGHS computes nine static features,
including the fraction of integer variables. The node queue, cut pool and
pseudocost structures retain this summary so that even rules called deep in
the search can access it. At each call site, HiGHS assembles a read-only context
from the relevant signals and the instance summary. For F, G and H, it also
includes selected observations of the current search, such as the gap or tree
size. H receives additional information about both children (Table~\ref{tab:features}).
This wiring lets the model combine information that was previously held in
different parts of the solver. A compiled rule can therefore vary the branching
budget across instances of similar size and revise it as the gap closes.

\textbf{Feedback.} HiGHS records LP iterations spent on strong branching,
separation and heuristics. We add counts of unreliable branching decisions,
leaf depths and reasons for closing nodes. Only the editor receives these
additional measurements, which the solver reports after each solve.

\textbf{Integration.} The evaluator checks that edits stay within marked
regions of a single header and rebuilds affected translation units. Each new
decision requires a default function, a context and a call site. Existing
functions retain their signatures and bodies, so the inherited program remains
executable (Appendix~\ref{app:carving}).

\textbf{Interface overhead.} At seed~0, $S_{\theta_0}$ and stock match in node and
LP-iteration counts on 140 of 141 audited common solves. On these 140, the geometric
mean default-to-stock time ratio is $0.990$ (Appendix~\ref{app:interface}). All comparisons with stock
include interface costs.

\section{Iterative Improvement of Coupled Decisions}
\label{sec:engine}

\subsection{Progressive Search over Decision Functions}
\label{sec:curriculum}

When a proposal changes several rules at once, its performance gives little
indication of which changes to retain. An expansion therefore introduces a
new decision at its default with earlier rules fixed. A refinement reopens
interacting rules together and can expose more state (Table~\ref{tab:curriculum}).
Stage $k$ inherits $\theta^{\mathrm{par}}=M_{k-1}$, with $M_0=\theta_0$.
The program with the highest measured fitness in its archive becomes $M_k$.

\textbf{Stage-specific search space.} Let $E_k$ be the editable functions at stage $k$,
$C_{kX}$ the fields available to function $X$, and $b_{kX}$ its inherited or default
body. The set of admissible programs is
\begin{equation}
  \Pi_k=\prod_{X\in\mathcal B}
  \begin{cases}
    \Pi_X(C_{kX}) & X\in E_k,\\
    \{b_{kX}\} & X\notin E_k.
  \end{cases}
  \label{eq:stage-space}
\end{equation}
Here $\Pi_X(C_{kX})$ restricts a body to the fields declared in its stage-specific
context. Opening a function lets the model change the action at that decision point.
Adding a field lets it distinguish solver states that previously looked identical. The
inherited body remains valid when the context grows because it can ignore new fields.

Stage~1 opens A--F together because branching, node selection and cut selection jointly
shape the tree and the LP work at each node. Stage~2 adds cut generation (G) with A--F
fixed, so proposals differ only in how they generate cuts. The revised cuts change the
relaxation on which branching operates. Stage~3 therefore reopens A--G together and gives
F and G more state, allowing branching effort and cut generation to adapt to each other.
Stage~4 adds child selection (H), which uses local state to choose which child to explore first.
We compile $M_4$ once for validation (Appendix~\ref{app:features}).

\textbf{Incorporating solver knowledge.} Before each stage, the LLM agent writes a prompt describing the editable functions, the
meaning of their inputs and outputs, and their roles in the solver. The agent
distils pilot runs and earlier searches into strategy tips. The tips link general
conditions such as stalled dual bounds to possible revisions without naming
instances or listing their feature vectors. The tips stay fixed within a stage.
The LLM can explore other strategies within the interface constraints, and
measured fitness determines which program advances (Appendices~\ref{app:blockh} and~\ref{app:prompts}).

\subsection{Candidate Evaluation and Solver Feedback}
\label{sec:objective}

Within each stage we use the evolutionary search engine of \citet{li2025fmagent}
to select archived programs for revision. The LLM receives the selected code,
evaluation records and stage constraints, then returns a revised header.
The evaluator records its fitness and a summary of solver behaviour in the archive
(Appendix~\ref{app:engine}).

\textbf{Performance.} For instance $i$, let $\tilde t_i(\theta)$ be the solve time capped at
$T$, with unsolved instances assigned $T$. On an instance set $\mathcal I$ we report the
shifted geometric mean (SGM) and its relative reduction against a reference $\theta'$,
\begin{equation}
\begin{aligned}
\Phi_{\mathcal I,T}(\theta)&=\exp\!\left(\frac{1}{|\mathcal I|}\sum_{i\in\mathcal I}\ln(\tilde t_i(\theta)+s)\right)-s,\\
\rho_{\mathcal I,T}(\theta;\theta')&=1-\Phi_{\mathcal I,T}(\theta)/\Phi_{\mathcal I,T}(\theta'),
\end{aligned}
\label{eq:sgm}
\end{equation}
with $s=10$~s. On joint timeouts, the normalised dual integral averages the clipped
relative gap between the dual bound and the known optimum over time,
rewarding earlier progress. Let $\overline{\Delta\mathrm{DI}}$ denote the mean reduction
in this integral over joint timeouts, or zero if there are none (Appendix~\ref{app:sets}).
On the stage fitness set $\mathcal I_{\mathrm{fit}}$, the search maximises
\begin{equation}
  \begin{aligned}
  F(\theta) &= \rho_{\mathcal{I}_{\mathrm{fit}},T_k}(\theta;\theta^{\mathrm{ref}})\\
   &\quad + \lambda\,\overline{\Delta\mathrm{DI}}(\theta;\theta^{\mathrm{ref}}),\quad \lambda=0.08,
  \end{aligned}
  \label{eq:fitness}
\end{equation}
where $T_k$ is the stage limit. The reference is fixed within a stage, using the stage
parent in stages 1--2 and stock in stages 3--4.

\textbf{Solution verification.} For each solution reported as optimal, the
evaluator independently checks primal feasibility and recomputes the
objective. If the solution is infeasible or the recomputed value disagrees
with the reported value, the candidate receives $F_{\mathrm{fail}}=-50$
percentage points.

The editable rules guide the search while HiGHS derives bounds, prunes nodes
and certifies optimality. A change in search path can expose a defect in
these routines. Penalising every discrepancy with a known optimum could
therefore confound rule quality with exposure to solver defects. The evaluator
logs such discrepancies without changing fitness. Since a premature claim of
optimality can inflate fitness, we examine its effect on selection and count
identified false optima as timeouts in validation (Section~\ref{sec:headline}).

\textbf{Behavioural feedback.} The evaluator reports tree size and work per node
separately. For common solves, it reports the geometric mean node-count ratio.
Other measures include median LP iterations per node, LP work spent on strong
branching, separation and heuristics, and reliance on pseudocosts with few observations.
The revision prompt gives the LLM a summary of the measures relevant to the editable
functions, aggregated across instances without naming problems (Appendix~\ref{app:prompts}).

\subsection{Proxy-Based Screening}
\label{sec:proxy}

In stage~4, a full evaluation can occupy the worker pool for two hours.
After an initial validity check, the evaluator runs 51 parallel probes capped
at $600$~s. A linear surrogate fitted to earlier evaluations predicts a proposal's
SGM reduction on the fitness set from its relative solve times on the probes
(Appendix~\ref{app:proxy-design}). We add a correction $R$ for parallel slowdown
and a margin of $\kappa$ residual standard deviations $\sigma$ to the prediction
$\mu$. The stopping condition is
\begin{equation}
  \mu+R+\kappa\sigma<\tau,\qquad \tau=0\ \text{in stage 4}.
  \label{eq:stop}
\end{equation}
The margin favours full evaluation when predictions are uncertain. An unreliable fit triggers full evaluation. Stopped
programs receive $F_{\mathrm{stop}}=-5$ percentage points. Their code and
probe feedback remain available for later revisions. Completed programs
are ranked by measured fitness.

\section{Experimental Design}
\label{sec:setup}

\textbf{MIPLIB.} Validation covers all 240 benchmark instances of MIPLIB~2017
\citep{gleixner2021miplib}. Each solve uses one thread, a zero relative gap and a
$7200$~s limit. We report SGM and solved counts \citep{achterberg2013progress} for
all 240 instances, the fitness set (136) and the remaining 104. Stage~1
scores 134 of the 136 at $1800$~s. Stages~2--4 use all 136 at $7200$~s.
In stage~4, 18 of the remaining 104 contribute to screening and to the
aggregate feedback on stopped proposals (Appendix~\ref{app:sets}).

\textbf{Candidate selection.} Small perturbations can alter MIP search trees and
solve times substantially \citep{lodi2013variability}. To keep changes in solver
randomness from obscuring the effect of a revision, we compare candidates and
references on the same instance--seed pairs \citep{hutter2009paramils}.
All stages use the default HiGHS seed~$0$. One run per instance, as in the
MIPLIB~2017 test scripts \citep{miplib2024scripts}, lets us evaluate more
revisions within a fixed budget. All variants share the server, compiler
and build settings (Appendix~\ref{app:setup}). The curriculum uses
\texttt{gemini-3-pro-preview} for up to 50 iterations per stage
(Table~\ref{tab:engine}). 

\begin{figure*}[t]
  \centering
  \includegraphics[width=\textwidth]{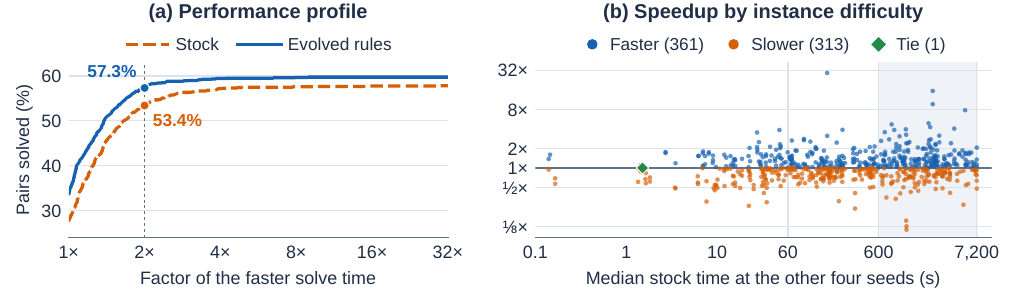}
  \caption{Performance after the optimality audit on MIPLIB~2017 across five solver seeds.
  \textbf{(a)} Fraction of all 1,200 instance--seed pairs each solver finishes within a factor of the faster solve time.
  Timeouts remain in the denominator. \textbf{(b)} Stock time divided by evolved time for the 675 pairs both solve.
  The shaded band marks instances with median stock times of 10--120 minutes at the other four seeds.}
  \label{fig:validation}
\end{figure*}

\textbf{Paired validation.} To control for machine load, each session pairs variants
with a fresh stock run at the same seed and divides 84 workers equally among configurations. Stage comparisons retain
seed~$0$. To test whether the gains persist beyond the seed used for selection,
we freeze $M_4$ and compare it with stock at HiGHS seeds $0,3,17,55,256$.
Means, sample standard deviations and $95\%$ Student intervals summarise the
five within-session gains.

\textbf{Search cost.} The estimated $9{,}957$ solver core-hours cover evaluations
up to the first appearance of the program ultimately selected in each stage.
SMAC and random search use this estimate as a stopping target. Table~\ref{tab:e4budget}
reports the calculation, preparation costs and LLM usage separately.

\section{Experimental Results}
\label{sec:results}

\subsection{Performance Across Solver Seeds}
\label{sec:headline}

Stock HiGHS solves 24 instances at some seeds but not others.
Of the 127 instances it solves at every seed, 105 have different node counts across
runs. Despite this variation, the same $M_4$ rules reduce solve-time SGM and increase
the solved count at every seed (Table~\ref{tab:multiseed}, Appendix~\ref{app:multiseed-fig}). SGM falls by $3.73\%$ to $6.21\%$,
averaging $4.88\%$ ($95\%$ CI $[3.78,5.97]$).
The net gain ranges from 2 to 10 solves, averaging $4.6$ ($95\%$ CI $[0.62,8.58]$).
Across the four seeds unused for selection, $M_4$ reduces SGM by $4.92\%$
and solves $5.25$ more instances on average.

For scale, the upgrade from SCIP 8.0 to 9.0 reduced solve-time SGM by $1.2\%$
on a MIPLIB~2017 subset and by $6.0\%$ on cases taking at least $1{,}000$~s
with at least one version \citep[Table~1]{bolusani2024scip}. That study used a
one-second shift and the same two-hour limit.

\textbf{Optimality audit.} Comparing recovered objectives with known MIPLIB~2017
optima reveals six false claims, four by $M_4$ and two by stock. In all six,
the first invalid step occurred in unchanged HiGHS code. Counting these claims
as timeouts reduces the mean gain from $5.07\%$ to $4.88\%$.

\textbf{Effect on selection.} Omitting one instance with a false optimum narrows $M_4$'s lead over
iteration~10 in stage-4 SGM reduction from $1.45$ to $0.63$ percentage points.
Excluding all three affected instances from all 24 fully evaluated proposals and stock leaves $M_4$
first by fitness, $0.43$ points ahead of iteration~15. Charging inferred false
optima as timeouts puts four proposals ahead of $M_4$ by up to $0.95$ points
in SGM reduction (Appendix~\ref{app:audit}).
The five-seed validation uses the originally selected $M_4$.

\textbf{Gains beyond the fitness set.} SGM falls at every seed on the
fitness set and on the remaining 104 instances.
The mean reductions are $3.74\%$ and $6.30\%$, respectively.
On the 86 instances used for neither scoring nor screening during the four stages,
SGM falls by $4.27\%$ on average (Appendix~\ref{app:multiseed-fig}).

\textbf{Solve times.} On the 124 instances both solvers finish at every seed,
SGM falls by $5.03\%$ to $9.31\%$ across seeds (Appendix~\ref{app:mechanism}).
The evolved rules finish within twice the faster time on
$57.3\%$ of instance--seed pairs, compared with $53.4\%$ for stock
(Figure~\ref{fig:validation}(a), \citealp{dolan2002profiles}).

\textbf{Distribution of gains.} Figure~\ref{fig:validation}(b) shows substantial variation
among the 675 instance--seed pairs solved by both configurations. The clearest separation
occurs on instances that typically take stock 10--120 minutes. The evolved rules finish
sooner in 173 of 277 such pairs. Including timeouts, SGM in this band falls by
$10.66\%$ to $14.88\%$ across seeds, compared with little average change below one minute.
Instances whose median stock time reaches the limit account for three of the $4.6$
extra solves per seed (Table~\ref{tab:difficulty}).

\begin{table}[t]
  \centering\small
  \caption{Audited performance by median stock time at the other four seeds.
  Entries are means across seeds, with sample standard deviations for SGM gains.}
  \label{tab:difficulty}
  \setlength{\tabcolsep}{3pt}
  \begin{tabular}{@{}lrrr@{}}
    \toprule
    Stock time & Count & SGM gain (\%) & $\Delta$ solved \\
    \midrule
    Below 1 min & 32.4 & $-0.4\pm6.8$ & $0.0$ \\
    1 to 10 min & 45.6 & $+4.3\pm5.1$ & $0.0$ \\
    10 to 120 min & 62.8 & $+12.6\pm1.6$ & $+1.6$ \\
    At limit & 99.2 & $+1.6\pm1.4$ & $+3.0$ \\
    \bottomrule
  \end{tabular}
\end{table}

\subsection{Analysis of Decision Families}
\label{sec:families}

\textbf{Joint revisions.} Of the 47 fully evaluated stage-3 proposals, 35 change multiple
functions and 29 span decision families, including 28 that combine branching and cut
management. In all 41 cases with a parent from stage~3, the prompt included the parent's
tree-size ratio and median LP iterations per node. Relative to $M_2$, the selected
program changes only F and G, the two functions given more state. Both use instance
descriptors and dynamic search state (Appendix~\ref{app:trace}).

\textbf{Decision-family ablation.} Each ablation restores one family of functions to
its stock implementation and leaves the other functions unchanged. We rebuild HiGHS
for each variant and test it alongside stock and $M_4$ on all 240 instances at seeds
$0,3,17$. In these
sessions, $M_4$ reduces SGM by $4.92\pm1.59\%$ relative to stock. Table~\ref{tab:families}
reports the loss in this gain after each ablation.

\begin{table}[t]
  \centering\small
  \caption{Loss in SGM gain after restoring one family to its default implementation.
  Entries are percentage points, averaged over three seeds. The last two columns split the
  same comparison by instance set.}
  \label{tab:families}
  \setlength{\tabcolsep}{2pt}
  \begin{tabular}{@{}lrrr@{}}
    \toprule
    Family restored & All (mean $\pm$ sd) & Fitness & Remaining \\
    \midrule
    Branching & $3.75\pm1.67$ & $4.70$ & $2.53$ \\
    Cut management & $3.30\pm0.32$ & $2.47$ & $4.37$ \\
    Node and child & $0.74\pm2.88$ & $0.17$ & $1.49$ \\
    \bottomrule
  \end{tabular}
\end{table}

Restoring either branching or cut management reduces the gain at all three seeds
and removes more than half of the mean improvement. Each ablation measures the
value of one family in the presence of the other evolved rules. The two losses
can therefore overlap. Together they amount to $7.05$ percentage points,
exceeding the $4.92\%$ gain of the complete program.

Branching contributes more on the fitness set, but cut management contributes more
outside it. Evaluating only on the fitness set would thus understate the role of cuts.
The effect of node and child selection varies in sign (Appendix~\ref{app:ablation}).

\subsection{Tree Size and Time per Node}
\label{sec:work}

Within each seed, the geometric mean time ratio equals the product of the geometric mean ratios for node count and time per node (Appendix~\ref{app:mechanism}). To amortise root
processing, we require both solvers to finish and process at least 100 nodes each,
leaving 89--92 audited pairs per seed.

\begin{table}[t]
  \centering\small
  \caption{Changes in geometric means relative to stock on matched solves (\%).
  The last column repeats the time-per-node comparison on the same 76 instances at
  every seed. Negative values indicate reductions.}
  \label{tab:node-summary}
  \setlength{\tabcolsep}{3pt}
  \begin{tabular}{@{}lrrrr@{}}
  \toprule
  & \multicolumn{3}{c}{Matched within seed} & Fixed 76 \\
  \cmidrule(lr){2-4}\cmidrule(l){5-5}
  Seed & Nodes & s/node & Time & s/node \\
  \midrule
  0 & $-2.9$ & $-12.8$ & $-15.4$ & $-11.2$ \\
  3 & $+7.8$ & $-13.2$ & $-6.5$ & $-13.4$ \\
  17 & $+1.7$ & $-12.2$ & $-10.7$ & $-11.5$ \\
  55 & $+7.8$ & $-14.4$ & $-7.7$ & $-13.0$ \\
  256 & $+7.9$ & $-12.9$ & $-6.1$ & $-8.4$ \\
  \midrule
  Mean & $+4.4$ & $-13.1$ & $-9.3$ & $-11.5$ \\
  \bottomrule
  \end{tabular}
\end{table}

At four of five seeds the solver processes more nodes yet finishes sooner on average
(Table~\ref{tab:node-summary}). Node counts change by $+4.4\pm4.9\%$ on average, while
time per node falls by $13.1\pm0.8\%$. Restricting the analysis to the 76 instances that
meet both criteria at every seed gives a reduction of $11.5\pm2.0\%$, again with the same
sign throughout. Among matched solves taking stock over ten minutes, both factors help
on average. Trees shrink by $7.6\%$ and time per node falls by $8.6\%$
(Appendix~\ref{app:mechanism}).

\textbf{LP work per node.} In a separate seed-0 session with LP counters enabled,
we find 93 qualifying pairs. LP iterations per node fall by $15.6\%$ while seconds per LP
iteration change by $+0.3\%$. Median strong-branching iterations per node fall from $22.7$
to $9.7$. Strong branching accounts for $66\%$ of the mean reduction in LP iterations per
node (Table~\ref{tab:lpsplit}).

The two families most often revised together also account for the largest
ablation losses (Table~\ref{tab:families}). Their LP costs move in opposite
directions. Separation adds $3.6$ iterations per node on average, while strong
branching saves $58.9$, helping the solver process a larger tree in less time.

\textbf{Implications for evaluation.} Ranking matched solves by geometric mean tree size
would favour stock at four seeds, whereas solve time favours the evolved rules at all five.
This difference supports selecting by solve performance. The evaluator reports tree size
and LP work separately in the revision prompt.

\begin{figure*}[t]
  \centering
  \includegraphics[width=\textwidth]{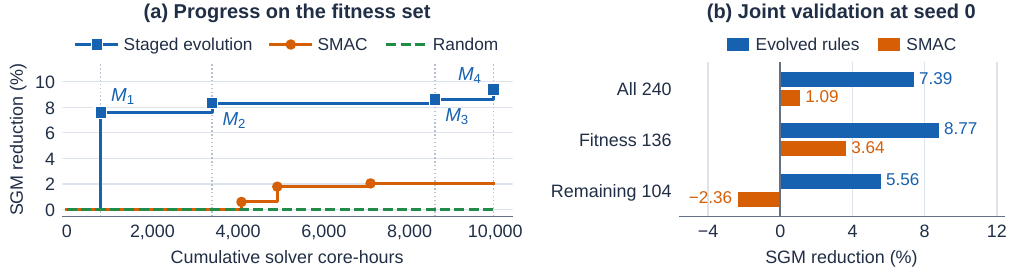}
  \caption{Program evolution and configuration of stock HiGHS.
  \textbf{(a)} Steps show gains on the fitness set against cumulative solver cost.
  Squares mark seed-0 stage validations at estimated cumulative costs, with identified false optima charged as timeouts.
  SMAC and random search use their incumbent configurations during search.
  \textbf{(b)} The final SMAC configuration and $M_4$ share a fresh stock run on all 240 instances at solver seed~0, also used for selection.}
  \label{fig:e4}
\end{figure*}

\subsection{Staged and Joint Search}
\label{sec:res-control}

\begin{table}[t]
  \centering\small
  \caption{Stage comparisons on all 240 instances at solver seed~0, also used for selection. Each row compares two
  sets of rules with the same stock run. We charge identified false optima as timeouts
  (Appendix~\ref{app:audit}).}
  \label{tab:staged}
  \setlength{\tabcolsep}{3pt}
  \begin{tabular}{@{}lrr@{}}
  \toprule
  Rules compared & SGM gain (\%) & $\Delta$ solved \\
  \midrule
  $M_1\to M_2$ & $4.81\to5.08$ & $-2\to-5$ \\
  $M_1\to M_3$ & $4.16\to5.46$ & $-3\to-1$ \\
  $M_3\to M_4$ & $5.17\to8.53$ & $-2\to+3$ \\
  \bottomrule
  \end{tabular}
\end{table}

\begin{table}[t]
\centering\small
\caption{Audited SGM reductions (\%) at solver seed~0, also used to select the programs. Each session pairs both programs with a fresh stock run.}
\label{tab:control}
\setlength{\tabcolsep}{3pt}
\begin{tabular}{@{}llrrr@{}}
\toprule
Session & Search & Fitness & Remaining & All \\
\midrule
1 & Staged & $7.05$ & $7.27$ & $\mathbf{7.14}$ \\
  & Joint  & $9.27$ & $-6.03$ & $2.94$ \\
2 & Staged & $6.01$ & $4.90$ & $\mathbf{5.53}$ \\
  & Joint  & $5.40$ & $2.27$ & $4.06$ \\
\bottomrule
\end{tabular}
\end{table}

\textbf{Progress within the curriculum.} In paired seed-0 comparisons
(Table~\ref{tab:staged}), adding cut generation alone gains $0.27$ percentage points
but loses three solves. Joint refinement lets branching adapt to the changed LP relaxations.
The resulting $M_3$ gains $1.30$ points and two solves over $M_1$. Child selection adds
$3.36$ points and five solves over $M_3$ in their session, compared with
$0.91\pm1.41$ points in the three-seed ablation (Table~\ref{tab:ablation}).

\textbf{Joint search from the defaults.} Two joint searches start with all eight
default functions and their final inputs. Both use the full time limit throughout,
omit screening and receive behavioural feedback during evolution. Their fixed prompt describes rule interactions and recommends preserving stock behaviour
on easy instances while adapting to instance features and search state. The curriculum
provides stage-specific guidance (Appendix~\ref{app:prompts}).

The first joint search uses the curriculum model. Its first 73 proposals fall within
the solver-time target (Appendix~\ref{app:e4}). The second uses a different search seed
and a newer model, \texttt{gemini-3.1-pro-preview}. We test each selected program
alongside stock and the same staged program in a fresh seed-0 session.

The staged program leads on the full benchmark in both sessions, by $4.20$ and $1.47$
percentage points respectively (Table~\ref{tab:control}). In the first session, joint search leads on the fitness set.
On the remaining 104 instances, it runs $6.03\%$ slower than stock while $M_4$ reduces
SGM by $7.27\%$. In the second session both programs improve on stock across both sets.

In a separate seed-0 session, the four highest-ranked distinct programs from
the first joint search each gained over $9.8\%$ on the fitness set, compared
with $7.74\%$ for $M_4$. On the remaining 104, $M_4$ led all four
($+5.73\%$ vs.\ $-4.10\%$ to $+2.52\%$, Table~\ref{tab:runnerups}). These comparisons
assess the curriculum together with its stage-specific prompts, time limits and
screening policy. Across six sessions at solver seed~0, the same $M_4$ gained
$4.72\%$ to $8.53\%$ over stock (Appendix~\ref{app:audit}). We therefore compare
programs within sessions.

\textbf{The winner's curse.} Maximising a noisy score can inflate the apparent gain.
In the second joint search, five evaluations of identical code gave SGM reductions
of $6.37\%$ to $10.69\%$. The winning measurement exceeded their mean by $1.6$ points.
Instance choice also affects selection. Across 2,000 random splits of the 136 fitness
instances, we ranked the 87 entries in the first archive by SGM reduction on one half. The top entry's mean gain fell by $6.34$ points on the other half (Appendix~\ref{app:runnerups}).
We therefore estimate performance in fresh paired runs after selection.

\subsection{Screening in Stage 4}
\label{sec:res-proxy}

Of the 26 proposals, 24 proceeded to full evaluation. Stopping the other two
saved an estimated four hours. In full reruns, their audited solve-time SGMs
exceeded the stage parent's by $2.41\%$ and $9.48\%$, so neither stop missed
an improvement over the parent. The prompt that produced $M_4$ included
one stopped proposal and its probe feedback (Appendix~\ref{app:lineage}).
Appendix~\ref{app:proxy-design} reports calibration and costs in two further searches.

\subsection{Comparison with Algorithm Configuration}
\label{sec:res-config}

To assess the value of editing decision code, we run SMAC \citep{lindauer2022smac3}
and random search over 27 stock options covering presolving, LP algorithms,
branching, cut management and heuristics (Appendix~\ref{app:e4}). For example,
a configurator can set the number of observations required for reliable
pseudocosts. The decision interface also permits
changes to the formula that combines pseudocosts with other branching signals.
Both configurators use the solver-time target in Section~\ref{sec:setup}.

Changes to presolve reductions and LP algorithms can affect proof validity.
Some configurations systematically returned false optima in a pilot run
(Appendix~\ref{app:e4}). From the first trial, both configurators therefore check
claimed optima against known MIPLIB values and score false claims as timeouts.

\textbf{Search progress.} Both methods use growing subsets of the fitness set
(Figure~\ref{fig:e4}(a)). Random search retains the defaults. SMAC replaces them after
$4{,}076$ core-hours and reaches its final gain of $2.05\%$ at $7{,}087$ core-hours.
$M_2$ first appeared at an estimated $3{,}392$ core-hours.

\textbf{Joint validation.} We rerun stock, the final SMAC configuration and the evolved
rules together on all 240 instances at seed~0 (Figure~\ref{fig:e4}(b)). After audit, they
solve 144, 139 and 145 instances, respectively. SMAC improves SGM by $3.64\%$ on the fitness
set but increases it by $2.36\%$ on the remaining 104. The evolved rules reduce SGM by
$8.77\%$ and $5.56\%$, respectively. Over the full
benchmark, SGM falls by $1.09\%$ with SMAC and $7.39\%$ with the evolved rules.

\section{Conclusion}
\label{sec:conclusion}

Separating decision rules from state management lets LLMs revise interacting
components of a production MIP solver while preserving native execution.
In HiGHS v1.14.0, $M_4$ reduced solve-time SGM by $4.88\%$ and solved $4.6$ more
instances per seed on average, improving both measures at all five seeds.
These gains describe a fixed program evolved with Gemini 3 Pro Preview at solver
seed~0 and tested on MIPLIB~2017 with one thread, a zero relative gap and a two-hour limit.
In separate seed-0 comparisons, $M_4$ also outperformed the
joint-search and parameter-tuned alternatives. On matched solves, lower LP work
per node, particularly in strong branching, allowed the solver to process
larger trees in less time. Tree size alone would miss these gains. The framework
therefore selects candidates by end-to-end performance and provides the LLM with
internal solver measurements as context for further edits.

Other MIP solvers can adopt the same approach by exposing relevant search
state to editable rules, refining interacting decisions together and comparing
revisions under controlled conditions on representative instances.
Where edits can directly affect proof validity, selection should penalise false
optimality claims. Together, these principles can help make complex,
stateful algorithms amenable to sustained LLM-guided development.

\clearpage
\section*{Impact Statement}
Faster MIP solvers could reduce the cost of repeated planning and scheduling.
In our single-threaded MIPLIB~2017 tests with HiGHS v1.14.0, a zero relative gap
and a two-hour limit, gains were largest on instances that typically took stock
HiGHS 10--120 minutes (Table~\ref{tab:difficulty}). Whether savings offset search
costs depends on the workload and frequency of use (Appendix~\ref{app:e4}).
Changes in search behaviour can expose numerical defects in existing solver code
(Appendix~\ref{app:audit}). Before deployment, practitioners should independently
verify solutions and test revised rules on representative workloads.

\section*{AI Disclosure Statement}
An LLM agent used HiGHS code, execution profiles and pilot results to select
eight decision points and write stage prompts. LLMs generated the candidate
rules. AI tools also assisted with scripts, statistical checks and manuscript preparation.

\bibliographystyle{icml2027}
\begingroup
\interlinepenalty=10000
\bibliography{references}
\endgroup

\clearpage
\appendix
\onecolumn
\section{The Child-Selection Policy of \texorpdfstring{$M_4$}{M4}}
\label{app:blockh}

At each branching node, function H of $M_4$ selects a native rule ($1$--$8$) or returns $0$ to retain the default
(Table~\ref{tab:features}). The stage-4 prompt recommends continuous signals and discourages narrow ranges that
identify individual instances (Appendix~\ref{app:prompts}). The LLM chose the switching logic, using hard thresholds
on depth, gap and dual-bound stagnation to select a discrete action.

\lstset{language=C++,basicstyle=\ttfamily\scriptsize,commentstyle=\color{gray},
  breaklines=true,columns=fullflexible,keepspaces=true,showstringspaces=false,
  frame=single,framerule=0.3pt,rulecolor=\color{gray},xleftmargin=4pt,xrightmargin=4pt}
\begin{lstlisting}
inline int child_sel_policy(const ChildSelContext& c) {
    // 1. Safe default for shallow nodes and small trees.
    // The root heuristics (kRootSol) are highly tuned; do not disrupt them early.
    // For highly combinatorial or very large problems, the root LP goes stale faster.
    double depth_thresh = (c.inst_int_ratio > 0.7 || c.inst_num_col_log2 > 14.0) ? 8.0 : 12.0;

    if (c.depth < depth_thresh || c.tree_size_log2 < 8.0) {
        return 0; // Defer to stock (kRootSol)
    }

    // 2. Incumbent Hunting Mode
    // If we have no primal, or the gap is massive, prioritize finding a good solution.
    // kRootSol might pull towards an infeasible root; we want to minimize local objective loss.
    if (!c.has_primal || c.gap > 0.9) {
        if (c.num_obs >= 8) {
            return 7; // kWorstCost: dive toward the side with SMALLER pseudocost (cheaper)
        } else if (c.obj_sign != 0.0) {
            return 5; // kObj: follow objective coefficient sign
        }

        // Dive toward the side with FEWER inferences (easier to satisfy constraints)
        if (c.down_prio > c.up_prio * 2.0) return 3; // kUp
        if (c.up_prio > c.down_prio * 2.0) return 4; // kDown

        // Fallback if no reliable stats and no objective sign signal
        if (c.frac < 0.15) return 4; // kDown
        if (c.frac > 0.85) return 3; // kUp

        return 0;
    }

    // 3. Tree Shrinking / Bound Proving Mode
    // We have a reasonable incumbent. We want to improve the dual bound and prune.
    // If the dual bound is stalled, or we are deep, the root LP is less relevant.
    if (c.dual_stall > 0.25 || c.depth > 16 || c.tree_size_log2 > 12.0) {
        // Aggressive fathoming: if very close to optimal and highly stalled
        if (c.gap < 0.05 && c.dual_stall > 0.5) {
            if (c.num_obs >= 8) return 2; // kBestCost: dive toward LARGER pseudocost to force cutoff

            // If unreliable pseudocosts, dive toward MORE inferences to force cutoff
            if (c.up_prio > c.down_prio * 2.0) return 3; // kUp
            if (c.down_prio > c.up_prio * 2.0) return 4; // kDown
        }

        // Otherwise, balance strong inferences with moderate objective degradation.
        if (c.num_obs >= 8) {
            return 1; // kHybridInferenceCost
        }

        // Unreliable stats deep in the tree: follow strong LP leaning
        if (c.frac < 0.15) return 4; // kDown
        if (c.frac > 0.85) return 3; // kUp

        return 0; // Fallback to stock
    }

    return 0;
}
\end{lstlisting}

\paragraph{Child selection across search states.} The function partitions the node state
into three regimes and returns the stock rule, $0$, on every path it does not
recognise. Near the root and in small trees ($\mathrm{depth}$ below $12$, or
below $8$ when the instance is combinatorial or large, or fewer than $2^{8}$
nodes seen) it defers to stock, whose root-solution rule is well tuned and
whose advantage decays as the root LP goes stale. Past that it splits on the
incumbent: with none, or with a gap above $0.9$, it dives for a solution,
towards the side with the \emph{smaller} pseudocost when at least eight
observations make pseudocosts usable, and otherwise along the objective sign,
the inference counts or the fractional part. With an incumbent in hand it
leaves stock alone unless the dual bound has stalled or the tree is deep or
large, and then inverts the objective: when the gap is nearly closed and the
bound badly stalled it dives towards the \emph{larger} pseudocost to force
cutoffs, and otherwise blends inference and cost.

\section{Decision Functions and Features by Stage}
\label{app:features}
Table~\ref{tab:curriculum} specifies the inputs added at each stage of the curriculum. Table~\ref{tab:features} defines the features available in
$M_4$. HiGHS computes static features after presolve and again after a root restart.
Dynamic features require $O(1)$ reads of solver counters per call.

\begin{table}[htb]
  \centering\footnotesize
  \setlength{\tabcolsep}{4pt}
  \caption{The four stages of evolution. All functions have access to static features from their introduction.}
  \label{tab:curriculum}
  \begin{tabular}{@{}cll p{8.5cm}c@{}}
    \toprule
    Stage & Operation & Editable & Newly available inputs & Parent $\to$ selected \\
    \midrule
    1 & Initialisation & A--F & Static features only & $\theta_0\to M_1$ \\
    2 & Expansion & G & G: gap, tree\_size\_log2, at\_root, dual\_stall, cut\_reject\_rate, frac\_var\_ratio & $M_1\to M_2$ \\
    3 & Joint refinement & A--G & F: gap, tree\_size\_log2; G: has\_primal & $M_2\to M_3$ \\
    4 & Expansion & H & H: gap, has\_primal, tree\_size\_log2, at\_root, dual\_stall and node-local fields & $M_3\to M_4$ \\
    \bottomrule
  \end{tabular}
\end{table}

\begin{table}[htb]
  \centering\footnotesize
  \setlength{\tabcolsep}{3pt}
  \caption{Feature context of the final surface ($M_4$; dynamic features were
  exposed progressively, Table~\ref{tab:curriculum}). $n$, $m$: columns and
  rows of the presolved model; $\mathcal{J}$: integer variables; $N$: nodes
  processed so far; $\bar z$, $\underline z$: incumbent value and global dual
  bound; $j$: branching variable at the current node.}
  \label{tab:features}
  \begin{tabular}{@{}llp{7.0cm}c@{}}
    \toprule
    Group & Feature & Definition & Functions \\
    \midrule
    \multirow{5}{*}{Static}
      & $n$, $m$, $n_{\mathrm{bin}}$ & number of columns, rows, binary columns & A--H \\
      & $\mathrm{int\_frac}$, $\mathrm{bin\_frac}$ & $|\mathcal{J}|/n$;\ $n_{\mathrm{bin}}/|\mathcal{J}|$ & A--H \\
      & $\mathrm{density}$ & $\mathrm{nnz}/(nm)$ & A--H \\
      & $\mathrm{frac\_eq}$, $\mathrm{frac\_le}$, $\mathrm{frac\_ge}$ & fraction of model rows with sense $=$, $\le$, $\ge$ (cut rows excluded) & A--H \\
    \midrule
    \multirow{7}{*}{Dynamic}
      & $\mathrm{gap}$ & $\min\{1,(\bar z-\underline z)/\max(1,|\bar z|)\}$; $1$ while no incumbent exists & F, G, H \\
      & $\mathrm{has\_primal}$ & indicator that an incumbent exists & G, H \\
      & $\mathrm{tree\_size\_log2}$ & $\log_2(1+N)$ & F, G, H \\
      & $\mathrm{at\_root}$ & indicator $[N=0]$ & G, H \\
      & $\mathrm{dual\_stall}$ & $(N-N_{\mathrm{lb}})/N$ for $N>0$ ($0$ at the root), $N_{\mathrm{lb}}$ the node count at the last improvement of $\underline z$ & G, H \\
      & $\mathrm{cut\_reject\_rate}$ & CMIR cuts rejected by the efficacy filter as a fraction of CMIR cuts generated, accumulated over the solve & G \\
      & $\mathrm{frac\_var\_ratio}$ & fraction of $j\in\mathcal{J}$ fractional in the current LP solution & G \\
    \midrule
    \multirow{5}{*}{Node-local}
      & $\mathrm{depth}$, $\mathrm{frac}$ & depth of the current node; $x_j-\lfloor x_j\rfloor$ & H \\
      & $\mathrm{up\_prio}$, $\mathrm{down\_prio}$ & average inferences observed after branching $j$ up / down & H \\
      & $\underline z_{\uparrow}$, $\underline z_{\downarrow}$, $\underline z_{v}$ & estimated lower bounds of the up and down children; bound of the current node & H \\
      & $\mathrm{root\_dir}\in[-1,1]$ & signed offset of the root-LP value of $x_j$ from the branching point & H \\
      & $\mathrm{obj\_sign}$, $\mathrm{num\_obs}$ & sign of $c_j$; number of pseudocost observations for $j$ & H \\
    \bottomrule
  \end{tabular}
\end{table}

\section{Evolutionary Search Procedure}
\label{app:engine}

Algorithm~\ref{alg:search} shows how we use the evolutionary search engine of
\citet{li2025fmagent} within each stage. The stage parent supplies the initial program. The mutation
parent is the program chosen for a particular revision. Stages 1 and 3 initialise the
stage parent's archive score to zero, while stages 2 and 4 use its measured score.
Table~\ref{tab:engine} lists the settings for each stage.

\begin{algorithm}[htb]
  \caption{Evolutionary search within one curriculum stage.
  $\mathcal{A}$ is the archive of candidates, $\mathrm{fb}(\theta)$ the
  feedback returned to the LLM (Section~\ref{sec:objective}), $\mathcal{E}$
  the set of inspiration programs shown alongside the mutation parent, $\tau$
  the screening threshold (Section~\ref{sec:proxy}).}
  \label{alg:search}
  \begin{algo}
    \item \textbf{Input:} stage parent $\theta^{\mathrm{par}}$, editable functions
      $E_k$, available fields $C_k=(C_{kX})_X$, fitness set $\mathcal{I}_{\mathrm{fit}}$,
      iteration budget $B$, stop threshold $\tau$, optional strategy tips $D_k$
    \item $P_k\gets\textsc{ComposePrompt}(E_k,C_k,D_k)$
      \hfill\textit{agent prepares the task description before search}
    \item $\mathcal{A}\gets\{\theta^{\mathrm{par}}\}$ with
      $F(\theta^{\mathrm{par}})$ as in Section~\ref{sec:objective}
    \item \textbf{for} $r=1,\dots,B$:
    \item \quad $\mathrm{op}\gets\textsc{Schedule}(r,\mathcal{A})$
      \hfill\textit{explore / exploit / crossover / fusion}
    \item \quad $\theta^{\mathrm{sel}},\ \mathcal{E}\gets\textsc{SelectParent}(\mathrm{op},\mathcal{A})$
    \item \quad $\theta\gets\textsc{LLM}\big(\theta^{\mathrm{sel}},\mathcal{E},\mathrm{fb}(\theta^{\mathrm{sel}});\ P_k\big)$
      \hfill\textit{rewrite bodies of editable functions}
    \item \quad \textbf{if} $\theta$ does not compile, edits a closed function, or
      fails a required solution check: $F(\theta)\gets F_{\mathrm{fail}}$
    \item \quad \textbf{else if} screening is active and \textsc{Screen}$(\theta,\tau)=\textsc{Stop}$: $F(\theta)\gets F_{\mathrm{stop}}$
    \item \quad \textbf{else} evaluate $S_\theta$ on $\mathcal{I}_{\mathrm{fit}}$;
      compute $F(\theta)$ by \eqref{eq:fitness} and $\mathrm{fb}(\theta)$
    \item \quad $\mathcal{A}\gets\mathcal{A}\cup\{\theta\}$; record parent and
      branch of $\theta$; increment the visit count of $\theta^{\mathrm{sel}}$
    \item \textbf{return} $\arg\max_{\theta\in\mathcal{A}}F(\theta)$
  \end{algo}
\end{algorithm}

\paragraph{Archive.} All candidates are kept in a single archive without
truncation, including those that failed or were stopped; each records its
mutation parent, its fitness, its evaluation metrics, its feedback digest and
the summary described below. Candidates produced by an \emph{explore}
operation start a new branch; all other candidates inherit the branch of
their mutation parent. The archive is thus a forest of lineages rooted at the
stage parent, which the selection and crossover operators exploit.

\paragraph{Parent selection.} Exploit and crossover operations choose the
mutation parent by an $\varepsilon$-greedy rule over the archive. Every
archive member with a recorded fitness is eligible, including failed and
stopped candidates; since these carry the lowest fitness values, they are
selected only when nothing better is available. A member is \emph{visited}
if it has been selected as mutation parent at least once. With probability
$\varepsilon$ (and always while no member has been visited) the unvisited
member with the highest fitness is selected, ties broken uniformly at
random. Otherwise, and whenever no unvisited member remains, the visited
member maximising
\begin{equation}
  \tilde F(\theta)+c_r\sqrt{\ln(1+N_r)/n_\theta},
  \qquad c_r=\max\{c_{\min},\ c_0-(c_0-c_{\min})\,r/R_c\},
  \label{eq:ucb}
\end{equation}
is selected, where $n_\theta$ is the number of times $\theta$ has been
selected, $N_r$ the total number of selections made so far, and the
exploration coefficient decays linearly from $c_0$ to $c_{\min}$ over the
first $R_c$ iterations (Table~\ref{tab:engine}). Here $\tilde F=500+1000\,F$
is the fitness on the implementation scale, on which one percentage point of
SGM improvement is worth ten units ($F_{\mathrm{stop}}$ and
$F_{\mathrm{fail}}$ are $450$ and $0$ on that scale), so the bonus term (at
most about one unit) breaks near-ties among visited parents; exploration comes from the unvisited branch of the rule.

\paragraph{Operators.} Four operators produce candidates, one per iteration.
\emph{Exploit} asks the LLM to improve the mutation parent given up to four
inspirations (its two nearest ancestors in the branch and its highest- and
lowest-fitness children), each shown with code, fitness, metrics and summary.
\emph{Crossover} prompts the LLM to recombine code
\citep{meyerson2024lmx}. It supplies the mutation parent and the best member
of each of two other branches, preserving the parent's structure. \emph{Fusion}
presents the best members of up to five branches and
asks for a synthesis. \emph{Explore} starts from the archive's best member,
presents the best member of every other branch through its summary only
(without code) as directions already taken, and asks for a different one.
The schedule is fixed: an explore phase to seed branches, an exploit phase,
then exploit by default with crossover and fusion on cooldowns and a forced
explore when the best fitness has stagnated (phase lengths, cooldowns and
stagnation window in Table~\ref{tab:engine}).

\paragraph{Prompt composition and iteration feedback.} The agent writes the system prompt $P_k$
once per stage. It specifies the objective, the editable functions $E_k$, the meanings
of their inputs $C_k$ and outputs, and the coding constraints. These include determinism,
constant work per node and no I/O or global state. Within these constraints, the LLM chooses how to map features to actions.
Optional tips $D_k$ suggest strategies within the admissible program space $\Pi_k$ (Appendix~\ref{app:prompts}).

The initial program supplies the header with comments on each decision function. The
user prompt changes with each iteration and includes the operator instructions, evolution
history and output format. It supplies the mutation parent's code, fitness, metrics,
feedback digest and summary, together with the inspiration programs selected by the
operator. Each operator makes one LLM call to produce a complete header. The evaluator
compiles the proposal without retrying failed edits. After evaluation, a second model call
compares the proposal and its parent using their code, metrics and any errors, then writes
a short structured summary for the archive.

\begin{table}[htb]
  \centering
  \caption{Reproduction settings for each curriculum stage and the
  first curriculum-free control of Section~\ref{sec:res-control}. $\varepsilon$:
  probability of selecting the best unvisited archive member; $c_0$,
  $c_{\min}$, $R_c$: UCB exploration coefficient and its decay horizon in
  \eqref{eq:ucb}. Proposal counts exclude the initial program and include both screening penalties.}
  \label{tab:engine}
  \footnotesize
  \setlength{\tabcolsep}{3pt}
  \begin{tabularx}{\linewidth}{lCCCCC}
    \toprule
     & Stage 1 & Stage 2 & Stage 3 & Stage 4 & Control \\
    \midrule
    Strategy & \multicolumn{5}{c}{\texttt{pipeline}; one population, no migration} \\
    Iteration budget & \multicolumn{4}{c}{50} & 100 \\
    Initial program (iteration 0) & $\theta_0$ & $M_1$ & $M_2$ & $M_3$ & $\theta_0$ \\
    Attempted / scored & 24 / 24 & 46 / 46 & 50 / 47 & 26 / 26 & 86 / 86 \\
    Archive capacity & \multicolumn{4}{c}{50} & 60 \\
    Engine random seed & \multicolumn{5}{c}{42} \\
    \midrule
    $\varepsilon$ & \multicolumn{5}{c}{$0.65$} \\
    $c_0$, $c_{\min}$, $R_c$ & \multicolumn{5}{c}{$1.0$, $0.4$, $100$ iterations} \\
    Opening schedule & \multicolumn{5}{c}{6 explore iterations, then 6 exploit iterations} \\
    Crossover cooldown & \multicolumn{5}{c}{6 iterations} \\
    Fusion cooldown / minimum branches & \multicolumn{5}{c}{16 iterations / 5 branches} \\
    Stagnation window (forced explore) & \multicolumn{5}{c}{20 iterations} \\
    Inspirations shown & \multicolumn{5}{c}{exploit $\le 4$; crossover 2; fusion $\le 5$} \\
    \midrule
    LLM & \multicolumn{5}{c}{\texttt{gemini-3-pro-preview}} \\
    Temperature / max output tokens & \multicolumn{5}{c}{$0.7$ / $32{,}000$} \\
    Standard calls per iteration & \multicolumn{5}{c}{1 mutation $+$ 1 summary (per evaluated candidate)} \\
    API timeout / retries & \multicolumn{5}{c}{300\,s / 3 (API errors only)} \\
    \midrule
    Fitness horizon $T_k$ & 1800\,s & 7200\,s & 7200\,s & 7200\,s & 7200\,s \\
    Instances used for fitness & 134 & 136 & 136 & 136 & 136 \\
    Concurrent solves & \multicolumn{5}{c}{85} \\
    Evaluation wall-clock limit & 7200\,s & 30000\,s & 15000\,s & 15000\,s & 15000\,s \\
    Proxy-based screening & off & off & off & on, $\tau=0$ & off \\
    $\kappa$ floor / cap and minimum $|\mathcal{D}|$ & \multicolumn{5}{c}{$1.28$ / $3$; $8$} \\
    Parallel-probe correction $R$ & \multicolumn{5}{c}{half of measured value, clipped to $[0,2.5]$\,pp} \\
    Full evaluation on poor fit & \multicolumn{5}{c}{$r_{\mathrm{S}}^2(\mu,y)<0.30$} \\
    Full evaluation on drift & \multicolumn{5}{c}{$>50\%$ unsolved, or $>5\times$ slower on the parent's $<120$\,s instances} \\
    \bottomrule
  \end{tabularx}
\end{table}

\section{Experimental Details}
\label{app:setup}

The experiments ran on a dedicated server with two Intel Xeon Platinum
8350C processors (32 cores each, 64 physical cores, 128 hardware threads at
2.6~GHz, $2\times48$~MB L3) and 1~TB of memory, running Ubuntu 22.04 (Linux
5.15) inside a Linux container. HiGHS v1.14.0 and every candidate were built
with GCC 11.4 and CMake 3.22 in Release configuration with link-time
optimisation disabled. During evolution up to 85 solves ran concurrently;
the single-seed validation runs spread 84 concurrent solves over three arms,
and each five-seed replicate spread the same 84 slots over two pools of 42
workers, so that all sessions carry the same total load.

The first three iterations of
stage~3 hit a $7200$-second evaluator wall-clock limit that was then raised
to the value in Table~\ref{tab:engine}; they produced no fitness and are
excluded from the archive counts. Iteration times for scored proposals sum to $270$ hours
across the four stages. The
curriculum-free control (Section~\ref{sec:res-control}) ran alone on the
same machine for about $185$ hours, the evaluation of its stage parent
followed by $86$ iterations, each of which produced a valid candidate; it
was stopped after iteration $86$, and its validation run followed under
the three-arm protocol.

\paragraph{Solver seeds.} The MIPLIB~2017 test scripts (v1.0.4) leave the default seed
unchanged for SCIP, CPLEX and Gurobi. In HiGHS, the seed affects cut generation and
primal heuristics. Changing it between stages could change both capped times and the
set of joint timeouts used to compare dual progress in \eqref{eq:fitness}. Using five
seeds per candidate would increase a full evaluation in stages 2--4 from 136 to 680
solves. The engine seed in Table~\ref{tab:engine} controls evolution independently.

\paragraph{Reproducibility.} Appendix~\ref{app:engine} specifies the search procedure and
settings. Appendix~\ref{app:prompts} describes the stage prompts and behavioural feedback
and gives the stage-4 task description and the feedback for $M_4$.

\section{Algorithm Configuration and Computational Costs}
\label{app:e4}

\paragraph{Setting.} Both arms use SMAC3 \citep{lindauer2022smac3}
(version 2.4.0) and differ only in how the next configuration is proposed:
the SMAC arm runs the algorithm-configuration facade with its default
random-forest surrogate over configuration and instance features, the
control arm the random facade, which draws uniform proposals from the same
space. Both arms use the same evaluation protocol.
The configured program is the stock binary, tuned on the fitness set
$\mathcal{I}_{\mathrm{fit}}$ with the $7200$~s limit, single thread and
HiGHS seed $0$; because the protocol pins the seed, the configurator runs
in deterministic mode, one solve per configuration--instance pair. Each trial uses the
capped solve time in Eq.~\eqref{eq:sgm}. In addition to the feasibility and
objective consistency checks in Section~\ref{sec:objective}, both configurators
compare each claimed optimum with the MIPLIB reference (Appendix~\ref{app:audit}).
A failed check assigns the time limit to that trial. The configuration
remains eligible for further trials. In a pilot run without the optimality
check, every configuration SMAC raced on $64$ or more instances
returned false optima, and the incumbent it adopted at $55\%$ of the budget
claimed $17$ false optima among its $75$ claimed optima (e.g.\ $-1654$ in
$4$~s on \texttt{map16715-04}, whose optimum is $-111$); counted as
unsolved, its $+12.5\%$ over stock became $-56.0\%$. Both arms therefore
used the rule from their first trial. The default
configuration, i.e.\ stock, is the initial design and is evaluated on all
$136$ instances first, so the incumbent is never worse than stock and every
later incumbent is compared with stock on shared instances. The
intensifier races a challenger against the incumbent on a growing set of
instances until it has been run on all $136$ or is discarded. The
configurator receives $16$ instance features from the published
MIPLIB~2017 feature table (logarithmic size in variables, constraints and
nonzeros; matrix density; the fractions of binary, integer and continuous
variables; the seven-class constraint histogram; objective and matrix
dynamism). Both arms run concurrently at $42$ workers each, the load of
every other session. Each trial is charged its measured solve time,
verification is not charged, and an arm stops when its cumulative charge
reaches the budget. Completing outstanding trials brings the totals to $10{,}027$ and
$10{,}037$ core-hours for SMAC and random search. Neither incumbent changes during
this overrun. We record the incumbent and budget consumed at
every incumbent change and at fixed fractions of the budget, including the
fractions at which the curriculum produced $M_1,\dots,M_4$.

\paragraph{Search space.} Table~\ref{tab:e4space} lists the $27$ tunable
options, those of HiGHS~v1.14.0 that steer its MIP search and the LP solves
inside it (presolve, LP solver and simplex strategy, cut-pool management,
pseudocost reliability, primal heuristics, symmetry detection and
restarts), with their defaults and ranges. Ranges follow the option record
of HiGHS; where the record's upper bound is unbounded a finite ceiling is
used and noted. Integer options with a lower bound of $0$ and a range
spanning decades are sampled log-uniformly on the range shifted by one.
Two values of the LP-solver options that the benchmark binary was built
without are dropped. Not tunable, and checked on every trial, are the
options that fix the protocol (time limit, random seed, threads,
parallelism), that redefine what counts as solved (relative and absolute
MIP gap, feasibility tolerances, objective bound and target), that
terminate the search early (node, leaf, stall-node and improving-solution
limits) and logging and output options. The option \texttt{mip\_pscost\_minreliable} sets a reliability threshold
for branching. The option \texttt{mip\_heuristic\_effort} controls heuristic effort.
The editable function E sets the cut diversity threshold (Table~\ref{tab:blocks}).

\begin{table}[htb]
  \centering\footnotesize
  \caption{The configurator's search space: the $27$ tunable options of
  HiGHS~v1.14.0 with the default value (the stock setting) and the range
  searched.}
  \label{tab:e4space}
  \setlength{\tabcolsep}{5pt}
  \begin{tabular}{lll}
    \toprule
    Option & Default & Range \\
    \midrule
    \multicolumn{3}{l}{\emph{Boolean}} \\
    \texttt{mip\_detect\_symmetry} & T & $\{\mathrm{T},\mathrm{F}\}$ \\
    \texttt{mip\_allow\_restart} & T & $\{\mathrm{T},\mathrm{F}\}$ \\
    \texttt{mip\_root\_presolve\_only} & F & $\{\mathrm{T},\mathrm{F}\}$ \\
    \texttt{mip\_heuristic\_run\_feasibility\_jump} & T & $\{\mathrm{T},\mathrm{F}\}$ \\
    \texttt{mip\_heuristic\_run\_rins} & T & $\{\mathrm{T},\mathrm{F}\}$ \\
    \texttt{mip\_heuristic\_run\_rens} & T & $\{\mathrm{T},\mathrm{F}\}$ \\
    \texttt{mip\_heuristic\_run\_root\_reduced\_cost} & T & $\{\mathrm{T},\mathrm{F}\}$ \\
    \texttt{mip\_heuristic\_run\_zi\_round} & F & $\{\mathrm{T},\mathrm{F}\}$ \\
    \texttt{mip\_heuristic\_run\_shifting} & F & $\{\mathrm{T},\mathrm{F}\}$ \\
    \texttt{mip\_allow\_cut\_separation\_at\_nodes} & T & $\{\mathrm{T},\mathrm{F}\}$ \\
    \texttt{presolve\_remove\_slacks} & F & $\{\mathrm{T},\mathrm{F}\}$ \\
    \midrule
    \multicolumn{3}{l}{\emph{Categorical}} \\
    \texttt{presolve} & choose & $\{$off, choose, on$\}$ \\
    \texttt{mip\_lp\_solver} & choose & $\{$choose, simplex, ipm, ipx$\}$$^{\mathrm{c}}$ \\
    \texttt{mip\_ipm\_solver} & choose & $\{$choose, ipx$\}$$^{\mathrm{c}}$ \\
    \texttt{mip\_lifting\_for\_probing} & -1 & $\{-1,0,1\}$$^{\mathrm{d}}$ \\
    \texttt{presolve\_reduction\_limit} & -1 & $\{-1\}\cup\{10^{3},10^{3.5},\dots,10^{6}\}$$^{\mathrm{e}}$ \\
    \midrule
    \multicolumn{3}{l}{\emph{Integer}} \\
    \texttt{simplex\_strategy} & 1 & $[0,4]$ \\
    \texttt{simplex\_dual\_edge\_weight\_strategy} & -1 & $[-1,2]$ \\
    \texttt{simplex\_primal\_edge\_weight\_strategy} & -1 & $[-1,2]$ \\
    \texttt{mip\_lp\_age\_limit} & 10 & $[0,200]$$^{\mathrm{ab}}$ \\
    \texttt{mip\_pool\_age\_limit} & 30 & $[0,1000]$$^{\mathrm{a}}$ \\
    \texttt{mip\_pool\_soft\_limit} & 10000 & $[1000,100000]$$^{\mathrm{ab}}$ \\
    \texttt{mip\_pscost\_minreliable} & 8 & $[0,64]$$^{\mathrm{b}}$ \\
    \texttt{mip\_max\_start\_nodes} & 500 & $[0,5000]$$^{\mathrm{ab}}$ \\
    \texttt{presolve\_substitution\_maxfillin} & 10 & $[0,50]$$^{\mathrm{b}}$ \\
    \midrule
    \multicolumn{3}{l}{\emph{Real}} \\
    \texttt{mip\_heuristic\_effort} & 0.05 & $[0,1]$ \\
    \texttt{presolve\_pivot\_threshold} & 0.01 & $[8\times10^{-4},0.5]$$^{\mathrm{a}}$ \\
    \bottomrule
  \end{tabular}
  \par\vspace{3pt}
  \begin{minipage}{0.92\linewidth}\footnotesize
  $^{\mathrm{a}}$~log scale.\quad
  $^{\mathrm{b}}$~the option record has no, or a far larger, upper bound; a
  finite ceiling of $5$--$20\times$ the default is searched.\quad
  $^{\mathrm{c}}$~the value \texttt{hipo} is dropped: the benchmark binary was
  built without it.\quad
  $^{\mathrm{d}}$~the record is unbounded above, but the code distinguishes
  only $-1$, $0$ and $>0$.\quad
  $^{\mathrm{e}}$~$-1$ is unlimited, followed by a half-decade ladder to
  $10^{6}$.
  \end{minipage}
\end{table}

\paragraph{Quality measure and final evaluation.} The quality of an
incumbent along the trajectory is the SGM gap (shift $10$~s, unsolved at
the limit) between the default configuration and the incumbent over the
instances in the fitness set on which both have been run in the arm's own session;
SMAC's internal average cost is not used, because an incumbent run on few
instances is judged mostly by which instances it received. At the end of
the budget the final incumbent of each arm that differs from the default
is run on all $240$ instances in one session with stock and $M_4$
($3\times28$ concurrent solves, HiGHS seed $0$), the protocol under which
each stage transition was validated (Appendix~\ref{app:stage-results}). The
incumbent and stock are the same binary with different option files, so no
build confound is possible in that pair. Gaps are computed within the
session, as in Table~\ref{tab:perhop}.

Figure~\ref{fig:e4}(a) uses the seed-0 validation session that first tested each
selected program. We take $M_1$ and $M_2$ from the first session, $M_3$ from the second,
and $M_4$ from the third. On the fitness set, their corrected gains over stock in the respective sessions are $7.59\%$, $8.32\%$, $8.61\%$ and $9.39\%$, respectively. In the separate
three-way comparison in Figure~\ref{fig:e4}(b), $M_4$ gains $8.77\%$ on the fitness set
and $5.56\%$ on the remaining 104 instances. Table~\ref{tab:audit} gives the full-set results before
and after correction.

\paragraph{Solver cost to reach the selected programs.} Figure~\ref{fig:e4}(a) places
$M_k$ at the cumulative cost of the evaluations through its first appearance in
stage~$k$, using the same convention for all preceding stages. Each stage continued
beyond that point before the archive winner was known. Panel A of Table~\ref{tab:e4budget}
uses these retrospective cutoffs. Appendix~\ref{app:setup} reports elapsed evaluation
time across all scored proposals.

One core-second corresponds to one second of a single-threaded solve. Stage~1 uses
the recorded cost of the 134-instance baseline at the $1{,}800$~s limit. Stages~2
and~3 use the mean cost of 38 full evaluations with per-instance timings from the
stage-3 continuation, rounded to the nearest core-second. The 38 attempts in stage~3
through $M_3$ include three evaluator timeouts and 35 scored proposals. In stage~4,
the recorded solve times, capped at $7{,}200$~s per instance, sum to $4{,}920{,}088$
core-seconds for ten full evaluations through iteration~12. This excludes the two
early stops. The estimated cost of the 84 attempts is $35{,}844{,}292$ core-seconds.

SMAC and random search use this estimate as their stopping target. For the first
joint search, measured times excluding the default program reach $9{,}894$ core-hours
at proposal 73 and cross the target at proposal 74. Selection for the comparison
uses the first 73 of the 86 proposals (Appendix~\ref{app:runnerups}).

\begin{table}[htbp]
  \centering\small
  \caption{Computational costs of developing and evaluating the decision rules.
  In panel C, the 328 requests for all stages include the 195 through the selected
  iterations. Token totals cover successful requests only.}
  \label{tab:e4budget}
  \setlength{\tabcolsep}{3pt}
  \begin{tabular*}{\linewidth}{@{\extracolsep{\fill}}lrrrr@{}}
    \toprule
    \multicolumn{5}{@{}l}{\textbf{A. Estimated solver cost through the selected programs}}\\[2pt]
    Program & Selected iteration & Charged attempts & Mean core-s per attempt & Cumulative core-h \\
    \midrule
    $M_1$ & 17 & 17 & $167{,}811$ & $792$ \\
    $M_2$ & 19 & 19 & $492{,}481$ & $3{,}392$ \\
    $M_3$ & 38 & 38 & $492{,}481$ & $8{,}590$ \\
    $M_4$ & 12 & 10 & $492{,}009$ & $9{,}957$ \\
    \bottomrule
  \end{tabular*}\par\vspace{5pt}
  \begin{tabular*}{\linewidth}{@{\extracolsep{\fill}}llr@{}}
    \multicolumn{3}{@{}l}{\textbf{B. Preparation for the four stages} (Appendix~\ref{app:prompts})}\\[2pt]
    Activity & Scope & Cost \\
    \midrule
    Solver profiling & 240 existing solve reports & No new solves \\
    Separator profiling & 36 instrumented runs & 7.04 core-h \\
    Branching pilots & 22 solves & 1.08 core-h \\
    Cut generation pilots & 12 solves & 1.00 core-h \\
    Child selection pilots & 240 solves & 17.11 core-h \\
    Single-threaded subtotal & 310 runs & 26.23 core-h \\
    \addlinespace[2pt]
    Earlier exploratory searches & 131 timed evaluations & 219.42 elapsed h \\
    Decision selection and prompt design & 8 decisions, 4 stage prompts & Not separately metered \\
    \bottomrule
  \end{tabular*}\par\vspace{5pt}
  \begin{tabular*}{\linewidth}{@{\extracolsep{\fill}}lrrrr@{}}
    \multicolumn{5}{@{}l}{\textbf{C. Recorded LLM usage during search}}\\[2pt]
    Search & Requests & Successful & Prompt tokens & Response tokens \\
    \midrule
    Earlier exploratory searches & 319 & 316 & $2{,}695{,}867$ & $1{,}219{,}124$ \\
    Staged, through selected iterations & 195 & 192 & $3{,}266{,}624$ & $1{,}297{,}198$ \\
    Staged, all 146 proposals & 328 & 322 & $6{,}775{,}966$ & $2{,}060{,}157$ \\
    Joint search 1 (86 proposals) & 185 & 185 & $2{,}422{,}311$ & $1{,}298{,}746$ \\
    Joint search 2 (87 proposals) & 189 & 189 & $2{,}872{,}462$ & $1{,}315{,}960$ \\
    \bottomrule
  \end{tabular*}
\end{table}

\paragraph{Preparation and model usage.} Panel B separates single-threaded work
from the sum of elapsed times for evaluations that ran instances in parallel.
The agent used solver code, profiles and pilot results to select decision points and compose the
stage prompts. The search logs begin after prompt composition. Panel C counts all
logged requests, including initialisation, retries and summary generation. Its
195 requests through the selected iterations include calls for both screened-out
proposals. The 328 requests across all four stages also cover later proposals up
to the endpoints in Table~\ref{tab:engine}.

\section{MIPLIB Instance Sets}
\label{app:sets}

\paragraph{Fitness sets.} Stage~1 scores 134 of the 136 instances in the fitness set, omitting only
\texttt{net12} and \texttt{s250r10}. Stages~2--4 use all 136 (Table~\ref{tab:engine}). The set favours
large trees and timeouts but includes easy instances across structural families to capture slowdowns.
It excludes solves dominated by the root LP, unstable outcomes at the limit and cases with no dual-bound progress.
None of the remaining 104 instances enters Eq.~\eqref{eq:fitness} at any stage. Stage~4 uses 18 for screening
(Appendix~\ref{app:proxy-design}). SMAC and random search tune exclusively on the fitness set.
Appendix~\ref{app:prompts} describes the separate exploratory searches that used all 240 instances.

\paragraph{Dual integral.} The primal integral measures incumbent progress
over time \citep{berthold2013primalintegral}. Our fitness uses an integral of
dual-bound progress. For an instance $i$ left unsolved by both the
candidate and the reference $\theta^{\mathrm{ref}}$, the normalised dual integral in
\eqref{eq:fitness} is $\mathrm{DI}_i(\theta)=\frac1T\int_0^T
\min\{1,|z_i^\star-\underline z_i(t)|/\max(1,|z_i^\star|)\}\,\mathrm{d}t$,
where $z_i^\star$ is the optimal value listed by MIPLIB (for the few
instances without a known optimum, the clipped relative primal--dual gap at
the limit is used) and $\underline z_i(t)$ the dual bound at time $t$
($1$ before the first bound is available). The term in \eqref{eq:fitness}
is the mean of $\mathrm{DI}_i(\theta^{\mathrm{ref}})-\mathrm{DI}_i(\theta)$
over these instances and $0$ when there are none; its magnitude is of order
$10^{-2}$.

\section{Design and Calibration of Proxy-Based Screening}
\label{app:proxy-design}

The probe set $\mathcal{P}$, the probe limit $T_{\mathrm{P}}$ and the floor
on $\kappa$ of Section~\ref{sec:proxy} were fixed once, from data the search
had already produced, before screening began in stage~4.

\paragraph{Initial check.} Screening starts with a run of up to $300$~s on one instance.
A crash or invalid solution incurs $F_{\mathrm{fail}}$.

\paragraph{Probe set.} $\mathcal{P}$ was selected from the single-seed
validation run of $M_3$, in which stock, $M_1$ and $M_3$ were solved
concurrently under one load. An instance enters $\mathcal{P}$ if all three
arms solve it and the population standard deviation of $\ln(t+10)$ across the three arms
exceeds $0.17$: the instances on which the configurations then available
disagreed by more than the session noise. The same 51 instances served as probes in stage~4
and both follow-up searches, with 33 from the fitness set and 18 from the remaining 104 instances.

\paragraph{Surrogate fit.} Each probe contributes a feature
$\phi_j=\ln[(\tilde t_j(M_2)+s)/(\tilde t_j(\theta)+s)]$ comparing capped
solve times against the stage-3 parent $M_2$. The target is the SGM reduction
$y=100\rho_{\mathcal I_{\mathrm{fit}},T_k}(\theta;\theta^{\mathrm{ref}})$ on the fitness set.
Before each prediction, the evaluator computes the Spearman correlation $w_j$
between $\phi_j$ and $y$ over previously evaluated programs. Linear regression
on the weighted sum gives $\mu=a\sum_j w_j\phi_j+b$ and the residual standard
deviation $\sigma$. Table~\ref{tab:engine} gives the parallel slowdown correction
$R$, the bounds on $\kappa$ and the conditions for falling back to full evaluation.

\paragraph{Probe limit.} The $47$ candidates of stage~3 that received a full
evaluation have realised improvements $y$ over the stage-3 fitness
reference, the unmodified solver,
between $-21.4$ and $+7.6$ percentage points. Each was run once on
$\mathcal{P}$ with an $1800$-second limit, all $47$ concurrently;
observations at $600$ and $1200$~s are the same runs censored at the shorter
limit. For each limit we fit the weights $w_j$ and calibration $(a,b)$ within each
leave-one-out training fold. The Spearman correlation between held-out predictions
and measured gains was close to $0.70$ at all three limits (Table~\ref{tab:proxy-design}),
so we used the shortest, $T_{\mathrm P}=600$~s.

\begin{table}[htb]
  \centering
  \caption{Leave-one-out fidelity of the surrogate on the $47$ fully
  evaluated stage-3 candidates, by probe limit: Spearman correlation between
  held-out prediction $\mu$ and realised improvement $y$.}
  \label{tab:proxy-design}
  \begin{tabular}{lccc}
    \toprule
    Probe limit $T_{\mathrm{P}}$ & 600\,s & 1200\,s & 1800\,s \\
    \midrule
    Spearman $r_{\mathrm{S}}(\mu,y)$ & $0.704$ & $0.700$ & $0.693$ \\
    \bottomrule
  \end{tabular}
\end{table}

\paragraph{Floor on $\kappa$.} Screening errors have unequal costs. A false rejection
discards a promising candidate, while passing a poor candidate costs one full
evaluation. The floor on $\kappa$ is set where the first
error vanishes on the training data. On the held-out predictions at $600$~s,
with $\sigma=3.99$~pp the standard deviation of the residuals, rule
\eqref{eq:stop} with $\tau=0$ stops $13$ of the $47$ candidates at
$\kappa=1.28$ and none of the $21$ with $y>0$; at $\kappa=0$ it stops $27$,
among them $6$ of the $21$. The one-sided $90\%$ quantile was fixed as the
floor. The first stage-4 fit combined the 47 stage-3 proposals with four
earlier evaluations and the stage parent. Each subsequent fit incorporated all
full evaluations completed so far.

\paragraph{Calibration in use.} Tables~\ref{tab:gatecal} and~\ref{tab:screen-time}
cover proposals with a recorded screening decision and iteration time. We count
both screening stops and full evaluations on all 136 instances in the fitness set. The latter
include timeouts at the time limit and exclude runs with solver errors or incorrect
infeasibility claims.

For the 24 fully evaluated stage-4 proposals, the rank correlation between the
corrected prediction $\mu+R$ and the measured SGM reduction was $0.57$.
The mean absolute error was $2.14$ percentage points, compared with $2.95$ for A--G
and $2.89$ for A--H. Across the three searches, SGM fell by $0.26\%$ on average for
the 31 proposals flagged as promising and rose by $2.79\%$ for the other 61 fully
evaluated proposals.

\begin{table}[htb]
  \centering\small
  \caption{Prediction quality with 51 probes per proposal. Labelled proposals received
  a full evaluation. Spearman's $\rho$ compares predictions with measured SGM reductions
  on these proposals. Bias is the mean measured reduction minus the prediction.
  Bias and mean absolute error (MAE) are in percentage points.}
  \label{tab:gatecal}
  \setlength{\tabcolsep}{5pt}
  \begin{tabular}{lrrrrr}
    \toprule
    Run & screened & labelled & $\rho$ & bias & MAE \\
    \midrule
    Stage 4, H open                            & $26$ & $24$ & $0.57$ & $-0.66$ & $2.14$ \\
    Stage-3 continuation, A--G open            & $67$ & $36$ & $0.27$ & $-0.01$ & $2.95$ \\
    Joint A--H seeded from $M_4$               & $58$ & $32$ & $0.68$ & $-0.36$ & $2.89$ \\
    \midrule
    pooled                                     & $151$ & $92$ & $0.51$ & $-0.30$ & $2.71$ \\
    \bottomrule
  \end{tabular}
\end{table}

\paragraph{Evaluating the stopped programs.} We rebuilt the programs stopped at iterations 4 and 7
and ran them alongside the stage parent in a single session. Their SGMs were $1297.03$ and $1386.14$~s,
compared with $1264.20$~s for the parent. After correcting a false optimum shared by all
three configurations, the two programs took $2.41\%$ and $9.48\%$ longer by SGM. The
first solved two more instances than the parent, but the additional time it spent on
other instances outweighed these completions under the search metric.

\paragraph{Evaluation cost in additional searches.} One search continued stage~3
with seven editable functions (A--G). The other started from $M_4$ with all eight
functions editable (A--H). Across the three searches, median iteration times were
13--15 minutes for stopped proposals and 134--135 minutes for fully evaluated ones.
Multiplying the difference in medians within each search by its stop count gives
estimated savings of 62 and 52 hours in the two follow-up searches, respectively,
about $40\%$ of the projected time for evaluating every proposal in full.

\begin{table}[htb]
  \centering\small
  \caption{Screening stops and estimated time saved across the three searches.}
  \label{tab:screen-time}
  \setlength{\tabcolsep}{5pt}
  \begin{tabular}{@{}lrrr@{}}
    \toprule
    Search & Stops / total & Stop rate & Hours saved \\
    \midrule
    Stage 4 & $2/26$ & $7.7\%$ & $4$ \\
    A--G continuation & $31/67$ & $46.3\%$ & $62$ \\
    A--H from $M_4$ & $26/58$ & $44.8\%$ & $52$ \\
    \bottomrule
  \end{tabular}
\end{table}

\section{Validation Across Curriculum Stages}
\label{app:stage-results}

Each validation session pairs two intermediate programs with a fresh stock run.
Stages 1--4 selected iterations 17, 19, 38 and 12. The last of these was the tenth full
evaluation in its stage. We report the original readings here and the adjusted comparisons
in Table~\ref{tab:staged}.

\subsection{Tracing Joint Revisions in Stage 3}
\label{app:trace}

For each fully evaluated proposal, we compare the function bodies in its header
with those of its recorded parent, ignoring comments and whitespace. Functions A and F
govern branching, B governs node selection, and C, D, E and G govern cut management.
Six proposals have unchanged bodies under this comparison, six change
one function and 35 change several. Of the 29 proposals spanning multiple families,
16 touch all three, 12 touch only branching and cuts, and one touches only node selection
and cuts. For the 41 revisions of a previous stage-3 proposal, we match the two labelled
measurements in the prompt to their recorded values in the parent's feedback.

\paragraph{An example of inheritance.} Functions A--E have identical token sequences in
the initial stage-3 program (iteration 0) and the selected proposal (iteration 38). Functions F and G
both read instance descriptors, the current gap and tree size. The immediate parent of
iteration 38 is iteration 10.
Its prompt contains the parent's node ratio of $0.920$ and median of $140.5$ LP iterations
per node. In the strong-branching budget, the parent multiplies the current allowance by
$0.6$ when the gap $g$ falls below $0.05$. The revision replaces that factor with
$\min(1,0.6+4g)$, scales the response to tree size by the number of columns, and changes
how cut generation combines LP size and density. The resulting node ratio is $0.883$ and
the median is $131.2$ LP iterations per node. The recorded SGM on the fitness set falls from
$1{,}263.59$ to $1{,}215.46$~s while reported solves fall from 86 to 82. These are
search measurements for the joint revision. Both functions pass unchanged into stage~4.

\begin{table*}[t]
  \centering\small
  \caption{Uncorrected gains along the curriculum, each within the three-arm validation
  run that measured it (stock re-run inside each run). SGM improvement is
  over that run's own stock arm on all 240 instances; solved change is
  versus that run's stock. Single replicate (seed 0); the primary replication covers $M_4$ (Table~\ref{tab:multiseed}). Values with the identified false
  optima charged are given in Appendix~\ref{app:audit}.}
  \label{tab:perhop}
  \setlength{\tabcolsep}{5pt}
  \begin{tabular}{llcc}
    \toprule
    Validation run & Configuration & SGM vs.\ stock & Solved change \\
    \midrule
    \multirow{2}{*}{+G (stock=143)}
        & $M_1$ (A--F)        & $+4.22\%$ & $-2$ ($\to141$) \\
        & $M_2$ (A--F, +G)    & $+4.51\%$ & $-5$ ($\to138$) \\
    \midrule
    \multirow{2}{*}{A--G joint (stock=137)}
        & $M_1$ (A--F)        & $+3.80\%$ & $-3$ ($\to134$) \\
        & $M_3$ (A--G refined) & $+5.02\%$ & $-1$ ($\to136$) \\
    \midrule
    \multirow{2}{*}{+H (stock=141)}
        & $M_3$ (A--G refined) & $+4.74\%$ & $-2$ ($\to139$) \\
        & $M_4$ (A--G, +H)    & $+9.32\%$ & $+4$ ($\to145$) \\
    \bottomrule
  \end{tabular}
\end{table*}

\subsection{Lineage of \texorpdfstring{$M_4$}{M4} in Stage 4}
\label{app:lineage}

Stage~4 starts from $M_3$ with the default child order (iteration~0) and keeps functions A--G fixed.
Proposals 7, 10, 11 and 12 all have iteration~0 as their direct parent. Although screening stopped
proposal~7 before full evaluation, its code and probe feedback appeared in the prompt for proposal~10.
The model then generated proposals 11 and 12 from the same prompt, which supplied both 10 and 7
as inspirations. Proposal~12 ($M_4$) achieved the highest fitness. All 14 subsequent proposals
(iterations 13--26) used $M_4$ as their direct parent.

\section{MIPLIB Results by Seed and Instance Difficulty}
\label{app:multiseed-fig}

\begin{table*}[t]
\centering\small
\caption{Audited SGM reductions (\%) and solved counts for the same $M_4$ versus stock HiGHS.
Common solves are instances both solvers finish at the given seed. We report means and sample standard deviations
across all five seeds and across the four excluding solver seed~0, used for program selection.
The $95\%$ Student intervals refer to the five-seed means for sessions pairing $M_4$ with stock alone.}
\label{tab:multiseed}
\setlength{\tabcolsep}{4pt}
\begin{tabular}{lrrrrrr}
\toprule
Seed & All 240 & Fitness 136 & Remaining 104 & Common & Common $n$ & Solved, stock $\to M_4$ \\
\midrule
0   & $4.72\%$ & $5.78\%$ & $3.32\%$ & $8.68\%$ & 136 & $142\to144$ ($+2$) \\
3   & $4.83\%$ & $2.93\%$ & $7.27\%$ & $5.90\%$ & 136 & $141\to144$ ($+3$) \\
17  & $4.89\%$ & $0.88\%$ & $9.91\%$ & $8.16\%$ & 134 & $138\to143$ ($+5$) \\
55  & $3.73\%$ & $2.88\%$ & $4.83\%$ & $4.65\%$ & 135 & $138\to141$ ($+3$) \\
256 & $6.21\%$ & $6.26\%$ & $6.14\%$ & $5.13\%$ & 134 & $135\to145$ ($+10$) \\
\midrule
All seeds & $\mathbf{4.88\pm0.88}$ & $3.74\pm2.24$ & $6.30\pm2.50$ & $6.50\pm1.81$ & --- & $\mathbf{+4.60\pm3.21}$ \\
Excluding 0 & $4.92\pm1.01$ & $3.24\pm2.23$ & $7.04\pm2.16$ & $5.96\pm1.55$ & --- & $+5.25\pm3.30$ \\
$95\%$ CI (all) & $[3.78,5.97]$ & $[0.96,6.53]$ & $[3.19,9.40]$ & $[4.25,8.75]$ & --- & $[0.62,8.58]$ \\
\bottomrule
\end{tabular}
\end{table*}

\paragraph{Excluding screening probes.} On the 86 instances used for neither fitness nor screening in the four stages,
$M_4$ improves both metrics at every seed, averaging $4.27\%$ lower SGM and $3.6$ additional solves.

\paragraph{Performance profile.} For each instance and seed, we divide each completed solve time by the faster
of the available solve times. When only one configuration finishes, it receives a ratio of one. A timeout receives an
infinite ratio. Figure~\ref{fig:validation}(a) plots the fraction of all 1,200 pairs with a ratio at most the horizontal
coordinate. At a factor of one, the evolved rules match or beat stock on 404 pairs and stock matches or beats the
evolved rules on 333, including one tie. At a factor of 32, the curves include all 717 and 694 completed solves,
respectively. At a factor of two, the counts are 688 and 641.

\paragraph{Instance difficulty.} Figure~\ref{fig:validation}(b) uses the 675 common solves. These comprise
162, 228, 277 and 8 pairs in order of increasing difficulty. The 42 pairs solved only by the evolved rules and the
19 solved only by stock account for the net gain of 23 solves across five seeds. Table~\ref{tab:difficulty} includes
these pairs as well as joint timeouts. Table~\ref{tab:audit}(b) compares results before and after correction.

\section{Audit of Claimed Optima}
\label{app:audit}

A \emph{false optimality claim} declares a feasible but suboptimal solution
optimal. Evolution records discrepancies with the reference without altering
fitness (Section~\ref{sec:objective}). The reference itself can be inaccurate.
For validation we use MIPLIB~2017 optima with relative tolerance $10^{-4}$. For
\texttt{binkar10\_1} and \texttt{neos-5188808-nattai}, the value in the
benchmark's solution file is the objective of a reference solution that is
feasible only within tolerance; we use the exact optimum listed on the
instance page ($6742.20002$ instead of $6741.38002$, and $0.110287132$
instead of $0.110283623$).

\paragraph{Five-seed replication.} The replicates recorded status, time and
node count but no objective value. We recovered objectives for $1{,}415$ of
the $1{,}417$ readings reported as optimal. For $287$ seed-$0$ readings,
we used the objectives from the configurator baseline's endpoint session,
which used the same binaries and seed and matched the recorded node counts.
We re-solved the remaining readings with the same binaries, options and seed.
A re-solve supplied the objective only if its status and node count matched
the original record, our criterion for reproducing the original solve. Eleven
re-solves reached the time limit before the recorded node count; repeated
with a $14{,}400$~s limit, all eleven reproduced their reading. Two readings
of \texttt{neos-2746589-doon} (stock at seed $55$, $M_4$ at seed $3$) could
not be audited, because the search path on this instance differs between
runs; both re-solves returned the optimum. The re-solves supply objective
values only: they ran a different job mix from a replicate (the solved
readings of all five seeds, longest first, without the time-limited solves
that make up most of a replicate's load), so every time reported is that of
the replicate.

Six readings are false optimality claims (Table~\ref{tab:audit}a). All six
solutions are feasible within the solver's tolerances (largest row and
integrality violations $4.7\times10^{-7}$ and $7.2\times10^{-7}$) and their
objective values agree with the recomputed ones; they are wrong only in the
claim of optimality. Each reproduces in every repeated solve at its seed.

\paragraph{Cause.} We located the first invalid step of each false optimum
with the debug-solution mode of HiGHS, a compile-time option under which the
solver checks every global bound change, cut, clique, conflict and pruned
node against a known solution better than the claimed optimum. The
instrumented builds reproduce the node counts of the measured binaries. All
six false optima originate in stock HiGHS code:
\begin{itemize}[leftmargin=*,itemsep=1pt,topsep=2pt]
\item \texttt{blp-ic98} (three readings): reduced-cost fixing at the root,
  triggered when the sub-MIP of the root reduced-cost heuristic returns an
  incumbent, tightens the upper bound of an integer column below its value
  in the optimal solution. Stock at seed $256$ and $M_4$ at seed $17$ cut off
  the same column at the same bound and return the same objective value.
\item \texttt{traininstance6} ($M_4$) and \texttt{traininstance2} (stock): a
  dual (Farkas) proof of infeasibility of a node LP that a feasible solution
  violates, from which conflicts and cliques are then derived.
\item \texttt{map10} ($M_4$, seed $17$): cover and cMIR cuts that the
  tableau separator derives at the root from a valid aggregated row.
  Function~G of $M_4$ changes two settings of this derivation, extra scaling
  candidates for cMIR and a factor on the efficacy threshold; none of the
  invalid cuts used an extra scaling candidate, and each had an efficacy
  above the unmodified threshold, so stock code derives the same cuts from
  the same LP solution. With the options of a configuration that SMAC
  evaluated during its search, stock HiGHS itself returns a false optimum on
  \texttt{map10} ($-494.11$ against $-495$) through invalid cuts of the same
  kind.
\end{itemize}
None of the false optima stems from code that $M_4$ adds. $M_4$ changes the
search path, and the path decides whether a defect of stock HiGHS is
reached, as it does for stock across seeds and options.

\begin{table}[htb]
  \centering\small
  \caption{Audit of claimed optima. \textbf{(a)} False optimality claims in
  the five-seed replication and the first invalid step of each.
  \textbf{(b)} The reported comparisons as recorded (raw) and with every
  false optimum charged at the time limit and counted unsolved (adjusted): SGM
  improvement over the stock arm of the same run and change in instances
  solved. Five seeds: mean $\pm$ sd over replicates. Per-stage runs:
  identified false optima only.}
  \label{tab:audit}
  \setlength{\tabcolsep}{4pt}
  \begin{tabular}{llllll}
    \multicolumn{6}{l}{\textbf{(a)}}\\
    \toprule
    Arm & Seed & Instance & Claimed & Optimum & First invalid step \\
    \midrule
    stock & $0$   & \texttt{traininstance2} & $80160$     & $71820$     & Farkas proof of a node LP \\
    stock & $256$ & \texttt{blp-ic98}       & $4499.3236$ & $4491.4476$ & root reduced-cost fixing \\
    $M_4$ & $0$   & \texttt{blp-ic98}       & $4494.0288$ & $4491.4476$ & root reduced-cost fixing \\
    $M_4$ & $0$   & \texttt{traininstance6} & $28760$     & $28290$     & Farkas proof of a node LP \\
    $M_4$ & $17$  & \texttt{blp-ic98}       & $4499.3236$ & $4491.4476$ & root reduced-cost fixing \\
    $M_4$ & $17$  & \texttt{map10}          & $-492$      & $-495$      & cover/cMIR cut at the root \\
    \bottomrule
  \end{tabular}

  \vspace{8pt}
  \begin{tabular}{lllcccc}
    \multicolumn{7}{l}{\textbf{(b)}}\\
    \toprule
    & & & \multicolumn{2}{c}{SGM improvement (\%)} & \multicolumn{2}{c}{solved change} \\
    \cmidrule(lr){4-5}\cmidrule(lr){6-7}
    Run & Set & Arm & raw & adjusted & raw & adjusted \\
    \midrule
    Five seeds     & all 240   & $M_4$   & $+5.07\pm0.99$ & $+4.88\pm0.88$ & $+5.0\pm2.8$ & $+4.6\pm3.2$ \\
                   & Fitness 136 & $M_4$   & $+4.09\pm1.75$ & $+3.74\pm2.24$ & & \\
                   & Remaining 104 & $M_4$   & $+6.30\pm2.50$ & $+6.30\pm2.50$ & & \\
    \midrule
    Endpoint       & all 240   & SMAC    & $-0.20$ & $+1.09$ & $-6$ & $-5$ \\
                   & all 240   & $M_4$   & $+7.99$ & $+7.39$ & $+2$ & $+1$ \\
    \midrule
    Control 1      & all 240   & control & $+1.73$ & $+2.94$ & $-5$ & $-4$ \\
                   & all 240   & $M_4$   & $+7.86$ & $+7.14$ & $+4$ & $+3$ \\
                   & Fitness 136 & control & $+7.27$ & $+9.27$ & $-1$ & $0$ \\
                   & Fitness 136 & $M_4$   & $+8.32$ & $+7.05$ & $+1$ & $0$ \\
    \midrule
    Control 2      & all 240   & control & $+3.74$ & $+4.06$ & $+1$ & $+1$ \\
                   & all 240   & $M_4$   & $+6.26$ & $+5.53$ & $+7$ & $+6$ \\
    \midrule
    Per-stage +G   & all 240   & $M_1$   & $+4.22$ & $+4.81$ & $-2$ & $-2$ \\
                   & all 240   & $M_2$   & $+4.51$ & $+5.08$ & $-5$ & $-5$ \\
    Per-stage A--G & all 240   & $M_1$   & $+3.80$ & $+4.16$ & $-3$ & $-3$ \\
                   & all 240   & $M_3$   & $+5.02$ & $+5.46$ & $-1$ & $-1$ \\
    Per-stage +H   & all 240   & $M_3$   & $+4.74$ & $+5.17$ & $-2$ & $-2$ \\
                   & all 240   & $M_4$   & $+9.32$ & $+8.53$ & $+4$ & $+3$ \\
    \bottomrule
  \end{tabular}
\end{table}

\paragraph{Variation across sessions at solver seed~0.} On all 240 instances, $M_4$ reduced SGM relative to
its session's stock run by $4.72\%$ in the five-seed study (Table~\ref{tab:multiseed}),
$6.75\%$ in the ablation (Table~\ref{tab:ablation}), $8.53\%$ in the stage comparison,
$7.14\%$ and $5.53\%$ in the two joint-search comparisons, and $7.39\%$ in the configuration
comparison (Table~\ref{tab:audit}b). These sessions ran two, three or six solver variants concurrently.
Given this variation, we interpret each single-session result relative to the alternatives measured alongside
$M_4$ with the same stock reference.

\paragraph{Effect on the reported comparisons.} Table~\ref{tab:audit}b
charges every identified false optimum at the time limit and counts it as unsolved.
All six false claims in the five-seed comparison occur on the fitness set, so the gains on the remaining 104 instances in
Table~\ref{tab:multiseed} are unchanged. Counting the two unaudited readings as false for
either arm moves the means by at most $0.12$ points on all 240 instances and
$0.21$ points on the fitness set. The configurator's search scored every trial
with a false optimum as unsolved from its first trial
(Appendix~\ref{app:e4}), so its gain on the fitness set of $+2.05\%$ compares with the
adjusted $+3.74\pm2.24\%$ of $M_4$. The endpoint and control runs recorded
objective values and are corrected in full. The per-stage validation runs
recorded none: there a reading is corrected where its node count equals a
seed-$0$ path whose objective is known, which identifies the false optima of
stock (\texttt{traininstance2}), $M_1$ and $M_3$ (\texttt{blp-ic98}) and
$M_4$ (both of Table~\ref{tab:audit}a at seed $0$); the $M_2$ reading of
\texttt{blp-ic98} has the node count of $M_1$'s false path and is charged as
well. The other readings of these runs are not audited.

\paragraph{Effect on candidate selection.} Stage~4 varies only which child to
visit first. On \texttt{traininstance6}, $M_4$ (iteration~12) was the first
proposal to expose an invalid HiGHS infeasibility proof, finishing in $260$~s
against $1{,}083$~s for stock. Six of its 14 descendants also took a short path.
On all 136 fitness instances, $M_4$ led iteration~10 by $1.45$ percentage points in SGM reduction
($4.96\%$ versus $3.51\%$). Omitting only \texttt{traininstance6} from both programs and stock
reduces $M_4$'s gain by $0.96$ points and narrows the lead to $0.63$ points.

Assigning a discrepancy to each claimed optimum on \texttt{blp-ic98} or
\texttt{traininstance2} and to solves of \texttt{traininstance6} below
$60{,}000$ nodes reproduces the logged counts for all 24 fully evaluated
proposals. Rebuilding iterations 10, 11, 15 and 16 on \texttt{blp-ic98}
reproduced their recorded node counts and the same false optimum as $M_4$.

Omitting each proposal's suspected false optima from both sides of its comparison leaves
$M_4$ ahead of iteration~10 by $0.45$ points in SGM reduction, but the sets differ by proposal.
For a common comparison, we remove all three instances from every proposal and stock.
On the same 133 instances, $M_4$ ranks first by fitness (Eq.~\ref{eq:fitness}),
$0.43$ points ahead of iteration~15 ($6.073$ versus $5.639$ points).
On all 136 instances, charging inferred false optima at the
time limit puts iterations 10, 16, 15 and 11 ahead of $M_4$ by up to $0.95$
points in SGM reduction against the original reference. These comparisons rescore the archived proposals. Validation charges both solvers for identified false
optima in fresh runs (Table~\ref{tab:audit}b).

\section{Ablation of Decision Families}
\label{app:ablation}

We measure the conditional contribution of each decision family by restoring its stock
implementation while keeping the other families fixed at their evolved implementations.

\paragraph{Arms.} An ablated arm is $M_4$ with the bodies of one family of
blocks replaced by the stock-equivalent bodies of the seed header
(Section~\ref{sec:blocks}), every other block and all text outside the blocks
left byte-identical to $M_4$'s header, and the binary built with $M_4$'s own
recipe. The families follow the three decisions of branch-and-cut: variable
selection (A branching score, F strong-branching budget), node and child
selection (B node-queue key, H child-selection rule) and cut management
(C cut score, D root rounds, E orthogonality threshold, G cMIR strength).
A fourth arm reverts H alone; that arm \emph{is} $M_3$, and we use the binary
built in its own round, which lets the construction be checked: rebuilding
$M_3$ by reverting H inside $M_4$ reproduces the independently built binary's
node counts exactly on the probe instances. All $240$ instances, $7200$~s,
single thread, six arms of $14$ workers started together ($84$ concurrent
solves, the total in the five-seed validation), seeds $0$, $3$
and~$17$. A family's marginal contribution is
$\rho(M_4)-\rho(M_4\ \text{without the family})$ computed inside one session;
sessions are then averaged. False optima are charged at the time limit
throughout, as in Appendix~\ref{app:audit}.

\begin{table}[htb]
  \centering\footnotesize
  \caption{Marginal contribution of each family of decision functions inside
  $M_4$, measured as the loss in SGM gain in percentage points when only that family
  is restored to its stock implementation. Per-seed columns are over all $240$ instances;
  the last three columns are the mean $\pm$ sd over the three seeds. The first
  row is not a marginal but $M_4$'s own improvement over the stock arm of the
  same sessions. Marginals are differences taken within a session; absolute
  values are not comparable with runs of a different arm count.}
  \label{tab:ablation}
  \setlength{\tabcolsep}{3pt}
  \begin{tabular}{llrrrccc}
    \toprule
    & & \multicolumn{3}{c}{seed} & \multicolumn{3}{c}{mean $\pm$ sd} \\
    \cmidrule(lr){3-5}\cmidrule(lr){6-8}
    Family & Blocks & $0$ & $3$ & $17$ & all 240 & Fitness 136 & Remaining 104 \\
    \midrule
    \multicolumn{2}{l}{$M_4$ vs.\ stock}
      & $+6.75$ & $+4.09$ & $+3.91$ & $+4.92 \pm 1.59$ & $+3.99 \pm 3.18$ & $+6.09 \pm 0.62$ \\
    \midrule
    Variable selection      & A, F       & $+5.60$ & $+3.29$ & $+2.36$
      & $+3.75 \pm 1.67$ & $+4.70 \pm 3.14$ & $+2.53 \pm 1.32$ \\
    Node/child selection & B, H       & $+3.90$ & $-1.75$ & $+0.08$
      & $+0.74 \pm 2.88$ & $+0.17 \pm 2.98$ & $+1.49 \pm 2.85$ \\
    \quad H alone ($M_3$) & H   & $+2.47$ & $-0.27$ & $+0.52$
      & $+0.91 \pm 1.41$ & $+0.14 \pm 1.43$ & $+1.95 \pm 2.47$ \\
    Cut management          & C, D, E, G & $+3.35$ & $+3.59$ & $+2.97$
      & $+3.30 \pm 0.32$ & $+2.47 \pm 1.36$ & $+4.37 \pm 1.07$ \\
    \bottomrule
  \end{tabular}
\end{table}

\paragraph{Interpreting the losses.} Relative to the mean gain of $4.92\%$ in these
sessions, restoring branching leaves a $1.16\%$ gain and restoring cut management leaves
$1.61\%$. The three losses sum to $7.80$ points. Their excess over the complete gain is
$6.10$, $1.04$ and $1.50$ points by seed. Each contrast holds the other two families at
their evolved implementations, so the losses include effects shared across families.

\paragraph{Differences by instance set.} Restoring branching changes the mean gain on the fitness set
from $3.99\%$ to $-0.72\%$ and the gain on the remaining 104 from $6.09\%$ to $3.56\%$.
Restoring cut management leaves gains of $1.52\%$ and $1.72\%$, respectively.
Table~\ref{tab:families} reports the corresponding within-session differences, computed
before rounding.

\paragraph{Seed variation in node and child selection.} Its marginal is
$+3.90$, $-1.75$ and $+0.08$ at the three seeds, and is dominated by H.
H's benefit is concentrated in a handful of hard instances that $M_4$ finishes
just inside the limit and $M_3$ does not: at seed~$0$, $M_4$ solves eight that
$M_3$ leaves unsolved (among them \texttt{app1-2}, \texttt{gmu-35-40},
\texttt{gmu-35-50}, \texttt{neos-1171737} and \texttt{peg-solitaire-a3}, in
$3{,}800$--$6{,}600$~s), while at seeds~$3$ and~$17$ those instances are solved
by both arms or by neither. The corrected seed-0 gain over stock rises from $5.17\%$ for
$M_3$ to $8.53\%$ for $M_4$ in the separate stage comparison (Table~\ref{tab:audit}). In the
ablation session the same change adds $2.47$ points. Both contrasts are larger than the
average across three seeds.

\section{Tree Size and Work per Node}
\label{app:mechanism}

For a completed solve with $N$ nodes
and wall time $t$, the time ratio factors as
\begin{equation}
  \frac{t_{M_4}}{t_{\rm stock}} =
  \frac{N_{M_4}}{N_{\rm stock}}\cdot
  \frac{t_{M_4}/N_{M_4}}{t_{\rm stock}/N_{\rm stock}}.
  \label{eq:work}
\end{equation}

We apply Eq.~\eqref{eq:work} to the audited common solves with at least 100 nodes in
each tree. The geometric means include root processing in the time per node. The left
panel of Table~\ref{tab:mechanism} uses the eligible pairs at each seed and the right panel
further requires stock to take over 600 seconds at that seed. This timing condition
differs from the cross-seed difficulty classification in Table~\ref{tab:difficulty}.

\paragraph{Fixed instance sets.} Intersecting the five common-solve sets gives 124 instances.
In seed order $0,3,17,55,256$, their SGM reductions are $7.94$, $6.59$, $9.31$, $5.03$ and
$5.24\%$. Requiring both binaries to process at least 100 nodes at every seed leaves 76
instances. On these, the mean changes across seeds in geometric mean time, node count and
seconds per node are $-10.22\pm3.90\%$, $+1.43\pm4.03\%$ and $-11.48\pm1.96\%$
(Table~\ref{tab:node-summary}).

\begin{table}[htb]
  \centering\small
  \caption{Changes in geometric mean time, tree size and seconds per node for $M_4$ relative to stock (\%). Negative values indicate reductions. The right panel restricts each matched sample to the instances that took stock over ten minutes.}
  \label{tab:mechanism}
  \begin{tabular}{lrrrr@{\qquad}rrrr}
    \toprule
    & \multicolumn{4}{c}{Both trees $\geq100$ nodes} & \multicolumn{4}{c}{Also stock $>600$~s} \\
    \cmidrule(lr){2-5}\cmidrule(lr){6-9}
    Seed & $n$ & time & nodes & s/node & $n$ & time & nodes & s/node \\
    \midrule
    0   & 91 & $-15.4$ & $-2.9$ & $-12.8$ & 50 & $-24.6$ & $-14.7$ & $-11.6$ \\
    3   & 91 & $-6.5$  & $+7.8$ & $-13.2$ & 51 & $-10.3$ & $+1.7$  & $-11.8$ \\
    17  & 91 & $-10.7$ & $+1.7$ & $-12.2$ & 49 & $-15.4$ & $-12.4$ & $-3.4$ \\
    55  & 92 & $-7.7$  & $+7.8$ & $-14.4$ & 49 & $-17.6$ & $-6.7$ & $-11.7$ \\
    256 & 89 & $-6.1$  & $+7.9$ & $-12.9$ & 53 & $-10.4$ & $-6.1$ & $-4.5$ \\
    \midrule
    Mean & & $-9.3$ & $+4.4$ & $\mathbf{-13.1}$ & & $-15.7$ & $-7.6$ & $-8.6$ \\
    sd   & & $3.9$  & $4.9$  & $0.8$           & & $5.9$   & $6.4$  & $4.3$ \\
    \bottomrule
  \end{tabular}
\end{table}

On the longer solves, time per node decreases at all five seeds and node count decreases
at four. The relative contributions of these two factors differ even between sessions with
similar overall improvements, as the rows for seeds 3 and 256 illustrate.

\paragraph{LP iteration counts by component.} In a separate seed-0 session with LP counters enabled, we
decompose the time ratio using $t=N\,(L/N)\,(t/L)$, where $N$ is the node count and $L$ the
total LP iteration count. We again exclude identified false optima. For the 93 pairs with at
least 100 nodes in each tree, the geometric mean changes in the three factors are $-2.3\%$,
$-15.6\%$ and $+0.3\%$, giving a total time change of $-17.3\%$. For the 52 pairs where
stock takes over ten minutes, the changes are $-15.6\%$, $-8.8\%$ and $+0.5\%$, giving
$-22.7\%$ overall. The small change in seconds per iteration points to fewer iterations per
node as the main source of the per-node reduction.

Table~\ref{tab:lpsplit} uses the solver's own accounting to identify the source of the saved
iterations. For each instance and component we divide its LP iterations by that solver's
node count, subtract stock from $M_4$ and take the arithmetic mean of these paired
differences. Dividing each mean by the total mean change gives its share. This calculation
attributes $66\%$ of the net reduction to strong branching, with a small increase in
separation work. The medians describe typical levels and need not add up.

\begin{table}[htb]
  \centering\small
  \caption{LP iterations per node in the instrumented session ($n=93$). The first two columns give medians. The last two use arithmetic means so that the component changes sum to the total up to rounding.}
  \label{tab:lpsplit}
  \begin{tabular}{lrrrr}
    \toprule
    Component & Stock median & $M_4$ median & Mean change & Share \\
    \midrule
    Other LP work & $71.1$ & $66.9$ & $-18.2$ & $20\%$ \\
    Strong branching & $22.7$ & $9.7$ & $\mathbf{-58.9}$ & $\mathbf{66\%}$ \\
    Separation & $6.3$ & $7.7$ & $+3.6$ & $-4\%$ \\
    Heuristics & $11.1$ & $10.5$ & $-15.8$ & $18\%$ \\
    \midrule
    Total & $124.4$ & $115.1$ & $-89.3$ & $100\%$ \\
    \bottomrule
  \end{tabular}
\end{table}

\section{Joint Search Results by Instance Set and Session}
\label{app:runnerups}

The first joint search selected iteration 72 from its first 73 proposals. In the second
search, iteration 39 retained the top score through 87 evaluations. To examine variation
near the top of the first archive, we identified three repeated programs. Their two
measurements differed by $0.7$, $2.3$ and $2.6$ percentage points.

We re-ran the comparison with the four best \emph{distinct} candidates of the
first 73 proposals, against stock and $M_4$, six arms
of $14$ workers in one session ($84$ concurrent solves, seed $0$, all $240$
instances, false optima charged as in Appendix~\ref{app:audit}).

\begin{table}[htb]
  \centering\small
  \caption{The four highest-scoring distinct programs from the first joint search, evaluated alongside stock
  and $M_4$ in one session at solver seed~0. Search scores come from the archive. SGM reductions use this
  session's stock run. The gap is the reduction on the fitness set minus that on the remaining instances,
  in percentage points.}
  \label{tab:runnerups}
  \setlength{\tabcolsep}{5pt}
  \begin{tabular}{llrrrrr}
    \toprule
    Configuration & archive & search score & Fitness 136 & Remaining 104 & gap & solved \\
    \midrule
    $M_4$ (curriculum)      & ---          & ---      & $+7.74\%$  & $+5.73\%$ & $2.0$  & $140$ \\
    \midrule
    control, iteration $72$ & argmax       & $606.77$ & $+11.59\%$ & $-2.79\%$ & $14.4$ & $138$ \\
    control, iteration $57$ & 2nd distinct & $604.07$ & $+11.16\%$ & $-4.10\%$ & $15.3$ & $140$ \\
    control, iteration $41$ & 3rd distinct & $601.61$ & $+9.82\%$  & $+2.52\%$ & $7.3$  & $137$ \\
    control, iteration $29$ & 4th distinct & $586.57$ & $+12.25\%$ & $+0.49\%$ & $11.8$ & $140$ \\
    \midrule
    stock                   & ---          & ---      & ---        & ---       & ---    & $142$ \\
    \bottomrule
  \end{tabular}
\end{table}

\paragraph{Differences by instance set.} The fitness set deliberately favours large trees and timeouts
(Appendix~\ref{app:sets}). This difference in problem mix makes the gap alone insufficient to diagnose overfitting. The four joint programs gained more than $M_4$
on the fitness set, whereas $M_4$ led all four on the remaining instances. The gaps were $7.3$ to $15.3$
percentage points for the joint programs and $2.0$ points for $M_4$. In the second search, the four
highest-scoring programs produced identical node counts on the probes. Table~\ref{tab:control} reports
the selected program from that search.

\paragraph{Repeated measurements on the same instances.} In fresh sessions on the 136 fitness instances,
the two selected programs' SGM gains fell from $10.67\%$ to $7.27\%$ and from $10.69\%$ to $4.85\%$
before the optimality audit. Even within the second search, the same program at iterations $20$, $39$,
$76$, $78$ and $85$ gained $9.89\%$, $10.69\%$, $6.37\%$, $10.02\%$ and $8.35\%$ over the fixed reference.
The measurement used for selection was the largest of the five, $1.6$ points above their mean.

\paragraph{The winner's curse under random splits.} Fix the 87 entries of the first joint search
(including the initial program) and their recorded solve times. Let $A$ and $B$ be a uniformly random
partition of the 136 fitness instances into equal halves. Write $g_A(i)$ for program $i$'s SGM reduction
against the search reference on $A$, and $i_A$ for a maximiser of $g_A$. Since the halves are exchangeable,
$\mathbb{E}[g_A(i_A)]=\mathbb{E}[\max_i g_B(i)]$. Hence
\begin{equation*}
  \mathbb{E}\big[g_A(i_A)-g_B(i_A)\big]
  =\mathbb{E}\big[\max_i g_B(i)-g_B(i_A)\big]\geq 0.
\end{equation*}
The expected drop equals the expected loss on $B$ from selecting on $A$ instead of $B$.
Across 2,000 random splits, the mean drop was $6.34$ percentage points and the mean Spearman
rank correlation was $0.40$. These values quantify sensitivity to instance choice when selecting among fixed programs on 68 instances.
The original search ranked revisions by composite fitness on all 136 instances.

\section{Implementing the Decision Interface in HiGHS}
\label{app:carving}

A reusable decision interface needs an explicit location for each edit, access to local and
shared state, a default implementation and a way to observe its consequences. This section
describes the corresponding changes to HiGHS v1.14.0.

\paragraph{Selecting decision points.} A pilot experiment tested two changes together
in HiGHS's complemented mixed-integer rounding (cMIR) separator. These cuts
are based on mixed-integer rounding of aggregated rows \citep{marchand2001mir}.
The modified generator halved the minimum efficacy
threshold and extended the scaling search from three to six steps.
After $300$~s, the dual bound on \texttt{neos-3046615-murg} increased from $381$ to
$480$, while it remained at zero on \texttt{mad} and \texttt{markshare2}. This variation
motivated exposing the two controls to a state-dependent rule (G). Repeating
the comparison with the A--F rules of $M_1$ raised the bound on the same instance
from $442$ to $490$ and again left the other two bounds at zero. Each comparison
used six single-threaded solves at $300$~s each, or $0.50$ core-hours. Both controls
changed together in each comparison.

\paragraph{Branching score implementation.} HiGHS already computes branching scores
in \texttt{HighsPseudocost::getScore}. We keep the method and its access to the live
tables, gather the inputs into a read-only context and call the replaceable rule (A).
\begin{verbatim}
  highs_policy::BranchScoreContext c;
  c.upcost = upcost;
  c.downcost = downcost;
  c.cost_total = cost_total;
  c.inferencesup = inferencesup[col];
  c.ncutoffsup = ncutoffsup[col];
  ...              // and the nine instance descriptors
  c.inst_integer_frac = instFeatures_.integer_frac;
  return highs_policy::branch_score(c);
\end{verbatim}
The default \texttt{branch\_score} implements the upstream formula. The same
interface exposes decisions previously expressed as constants, such as the cut
diversity threshold.

\paragraph{The feature context.} The nine static instance descriptors of
Table~\ref{tab:features} are computed once per solve, after presolve, and pushed
into the structures that own the call sites -- the node queue, the cut pool and
the pseudocost tables -- each of which stores them in one member and exposes
them to its context builders. They are therefore constant for a solve and cost
one pass over the presolved model. This is what lets a policy condition on the
instance at a point where the solver itself has no notion of one; it is also
why all eight functions see the same nine descriptors, which matters for a search
that edits several functions at once.

\paragraph{The contract.} A body may read only its context argument, must be
deterministic, keeps no state between calls and performs no I/O. Its output is
consumed in a fixed range by unchanged solver code: a score, a queue key, a
threshold, a count, a rule identifier. HiGHS retains responsibility for deriving valid cuts and bounds,
pruning nodes and certifying optimality. A change in trajectory can still
expose an existing solver defect (Appendix~\ref{app:audit}). Randomisation is held back from
the surface: HiGHS's random child rule stays out of the values block H may
return, so that a policy and the measurements taken on it stay reproducible.

\paragraph{Instrumentation.} HiGHS already tracks LP iterations spent on
strong branching, separation and heuristics. We add counters for branching
decisions made with unreliable pseudocosts, leaves fathomed by bound or
infeasibility, and mean and maximum leaf depth. The evaluator aggregates these
measurements across instances to provide feedback (Section~\ref{sec:objective}).

No decision reads the added counters. We check the interface with the original expressions
in place, comparing answers and node counts with a frozen stock binary on \texttt{neos17}
and other short instances before evolution. Appendix~\ref{app:interface} reports a separate
full-benchmark comparison.

\paragraph{Keeping candidates comparable.} The evaluator rebuilds only the
translation units that include the edited header. All candidates use the same
Release configuration with \texttt{FAST\_BUILD} enabled and interprocedural
optimisation disabled to limit changes in cross-module inlining. Searches use
isolated builds so each evaluation runs the binary compiled for that candidate.

\paragraph{Adding a decision point.} Each new function receives a context
containing the inputs available at its call site. The original expression
becomes the default body, and a function call replaces the expression in the
solver. Each body occupies a separately marked region of the same header.
The curriculum in Section~\ref{sec:curriculum} can therefore introduce a
new function without modifying any previously selected rule.

\section{Interface Overhead and Solver Behaviour}
\label{app:interface}

We ran stock, $S_{\theta_0}$ and $M_4$ in one seed-0 session with 28 workers per arm and all
240 MIPLIB instances. The default program includes the new calls, shared features and
counters. Agreement in node and LP-iteration counts provides a check for changes in search
behaviour.

\paragraph{Behaviour.} Both stock and $S_{\theta_0}$ reported optimality on 142 common
instances. Counts matched on 141 of these. Both falsely reported optimality on
\texttt{traininstance2}. Removing it leaves 140 matches among 141 common solves. On
\texttt{neos-2746589-doon} both reached the same optimum, taking 7,450 and 14,001 nodes
respectively. On two more instances stock finished near the limit while the default program
timed out with the same incumbent.

\paragraph{Cost and timing variation.} On the 140 corrected pairs with matching counts, the
geometric mean of the default-to-stock time ratio was $0.990$ and the sample standard
deviation of its logarithm was $0.205$. Over all 240 instances, after correction, SGM was
$1{,}228.97$~s for the default program and $1{,}233.32$~s for stock, with 141 and 143
solves. The small aggregate difference and wide variation in individual ratios motivate
pairing within sessions and replication across seeds.

\section{Stage Prompts and Solver Feedback}
\label{app:prompts}

\subsection{Decision Selection and Prompt Composition}

The agent combines the interface specification with observations available before
the first proposal of each stage. The resulting task description stays fixed within
a stage. The feedback digest changes after each evaluation.

\paragraph{Branching and node selection.} Profiles of existing MIPLIB runs identified
instances with substantial LP work in strong branching. The stage-1 prompt highlights
branching scores (A), open-node priority (B) and the strong-branching budget (F).
Separate tests varied the pseudocost reliability threshold and the budget multiplier.
Changing the multiplier from $1$ to $0.3$ on \texttt{map10} reduced strong-branching
LP iterations from $165{,}591$ to $61{,}443$ within $240$~s. On \texttt{timtab1}, solve
time rose from $87.75$ to $102.89$~s. The prompt recommends conditioning the budget on
instance features such as size and density.

\paragraph{Cut generation and joint refinement.} The stage-2 prompt gives the two
settings tested together in Appendix~\ref{app:carving}, a threshold multiplier of
$0.5$ and three extra scaling steps. It suggests trying them at large gaps and keeping
the defaults on small trees. Instrumented runs recorded the range of gaps, tree sizes
and fractions of integer variables with fractional LP values at calls to the separator.
The stage-3 prompt describes how G evolved with A--F fixed and suggests coordinating
these rules through shared features. This guidance uses the preceding stage directly.

\paragraph{Child selection.} In a comparison of six fixed child orders on 24 instances,
each order was fastest on at least one instance. Earlier exploratory programs also
chose an order once per solve. These observations motivated exposing the choice at
each branch. The stage-4 prompt proposes depth and dual-bound stagnation as signals
for switching. The search determines the switching thresholds. The
selected function (Appendix~\ref{app:blockh}) varies its depth threshold with the
fraction of integer variables and the number of columns.

\paragraph{Guidance for joint search.} Both joint searches used the same task
description throughout. It listed the inputs to all eight functions and explained
how cut generation can change which branching and child-selection rules work well.
It recommended retaining the defaults on easy instances and using instance structure
and live search state to decide when to change them. The joint prompt omitted the
specific cMIR settings tested in the pilot and the suggestion to switch child order
at deep nodes or when the dual bound stalls. Both searches received feedback on tree
size and LP work per node during evolution.

\paragraph{Pilot costs.} The $310$ single-threaded pilot runs took
$26.23$ core-hours. The $22$ branching tests used $1.08$ core-hours. The $12$ cMIR
solves used one core-hour, and $36$ instrumented runs used $7.04$ core-hours
including process startup. Testing six child orders on $24$ instances with a $200$~s
limit took $1.11$ core-hours. Two further sweeps of six orders on eight difficult
instances each reached the $600$~s limit in all $96$ solves, adding $16.00$ core-hours.

\paragraph{Earlier exploratory searches.} Two preliminary searches scored programs on all
$240$ instances with a $1{,}200$~s limit per instance. One evolved A--E and the other
also varied the strong-branching budget (F). This comparison informed the choice to
include F in stage~1, which started from the default functions and scored new proposals
on 134 instances. The stage-1 tips summarised how the cost of strong branching
varied with problem difficulty and recommended adapting the budget accordingly.
A separate search over child selection at initialisation used the 136 instances in the fitness set
at $7{,}200$~s and informed the stage-4 guidance on switching child order.
The A--E, A--F and child-selection searches recorded $45$, $42$ and $44$ timed evaluations
respectively ($66.62$, $64.56$ and $88.24$ elapsed hours with parallel solves,
Appendix~\ref{app:e4}).

\subsection{The Feedback Digest}
\label{app:digest}

Table~\ref{tab:digest} defines the rows of the digest and lists, as a reading
aid added here, the functions whose decisions each row mostly reflects. In
stages~1 and~4 the digest adds that a smaller tree pays only if total time
also drops.

\begin{table}[htb]
  \centering\small
  \caption{Rows of the feedback digest in stages~1 and~3. Stage~2 instead
  reports SGM and node ratios per difficulty band, the dual-bound gain on
  unsolved instances and the observed range of each live feature; stage~4
  omits the unreliable-branching row and marks the LP-work shares as
  background. ``Commonly solved'' refers to instances of
  $\mathcal{I}_{\mathrm{fit}}$ solved by both the candidate and the
  reference $\theta^{\mathrm{ref}}$.}
  \label{tab:digest}
  \begin{tabular}{@{}lp{7.0cm}l@{}}
    \toprule
    Quantity & Definition & Functions reflected \\
    \midrule
    tree-size ratio & geometric mean over commonly solved instances of $N(\theta)/N(\theta^{\mathrm{ref}})$ & A, B, H \\
    LP-work shares & LP iterations spent in strong branching, in separation, and in primal heuristics, as percentages of all LP iterations & F; C, D, E, G; -- \\
    unreliable branchings & percentage of branchings taken on a variable whose pseudocosts HiGHS still classifies as unreliable & F \\
    LP iterations per node & median over instances of mean LP iterations per node & C, D, E, G \\
    \bottomrule
  \end{tabular}
\end{table}

\subsection{Stage-4 Task Description and Digest}

The task description below omits internal filenames. The paragraph on difficulty
adaptivity contains the strategy tips for H. The subsequent digest records the evaluator's
feedback after running $M_4$.

\paragraph{Task description, stage 4 (function H).}
\lstset{language={},basicstyle=\ttfamily\scriptsize\linespread{0.95}\selectfont,breaklines=true,
  columns=fullflexible,keepspaces=true,showstringspaces=false,frame=single,
  framerule=0.3pt,rulecolor=\color{gray},xleftmargin=4pt,xrightmargin=4pt,
  commentstyle=\ttfamily\scriptsize,keywordstyle=\ttfamily\scriptsize}
\begin{lstlisting}
Improve the Mixed-Integer Programming (MIP) solver HiGHS by evolving ONE new
decision, BLOCK H, layered on top of a FROZEN champion configuration (blocks
A-G, already tuned -- you cannot see or change them). BLOCK H is the
CHILD-SELECTION RULE: after HiGHS branches on a variable at a node, which
child does the search dive into FIRST -- the UP branch (variable pushed up,
lower bound = ceil) or the DOWN branch (variable pushed down, upper bound =
floor)? A good first-dive finds incumbents sooner and prunes earlier; a bad
one wastes the whole subtree.

WHY THIS LEVER: the frozen A-G champion tunes SCALAR branch-and-cut knobs
(branching score, node key, cut selection/rounds, strong-branching budget,
CMIR strength). Those have hit a ceiling -- solve time is a near-perfect
tradeoff between tree size and per-node cost, and scalar knobs only slide
along it. Child-selection is a CONTROL-FLOW lever the scalar blocks cannot
reach: forcing a different rule changes tree size by 30-72% on many
instances, and the BEST rule is INSTANCE- and STATE-dependent. This is the
unexploited axis.

Unlike a once-per-solve setting, HiGHS calls your policy AT EVERY BRANCHING
NODE, so you may adapt the rule to the LIVE search state (depth, gap, dual
stall) as well as instance structure. HiGHS itself hard-codes ONE rule
(kRootSol) for the entire main solve and never adapts -- that is the gap.

You edit ONE function inside the BLOCK H markers:

    inline int child_sel_policy(const ChildSelContext& c)

It returns a RULE ID, evaluated PER NODE. The id maps to a HiGHS child-
selection rule:
    0 = DEFER -- keep the stock rule set at construction (SAFE DEFAULT; the
        main solve uses kRootSol, submip nodes use kHybridInferenceCost). No
        override. Returning 0 everywhere is byte-identical to the champion.
    1 = kHybridInferenceCost   5 = kObj
    2 = kBestCost              6 = kDisjunction
    3 = kUp                    7 = kWorstCost
    4 = kDown                  8 = kRootSol (explicit)
  Any value outside [1..8] defers (same as 0). kRandom is NOT available on
  purpose -- the policy MUST be deterministic.

What each HiGHS rule does when it picks the FIRST child:
    kUp        -- always dive the UP child first.
    kDown      -- always dive the DOWN child first.
    kRootSol   -- dive toward the child nearer the ROOT LP solution, weighted
                 by avg inferences (the stock main-solve rule).
    kObj       -- dive in the objective-improving direction (obj coeff sign).
    kBestCost  -- dive toward the LARGER-pseudocost side (fathom the costly
                 direction's counterpart first).
    kWorstCost -- dive toward the SMALLER-pseudocost (cheaper/feasible) side.
    kDisjunction -- dive toward the direction with MORE open nodes so far;
                 tie broken by objective sign.
    kHybridInferenceCost -- dive toward higher (1+avgInferences)/pseudocost.

SEED = identity: returns 0 for every node. iter0 therefore reproduces the
frozen champion EXACTLY (this is the incumbent you must beat).

OBJECTIVE -- the ONLY thing that matters: MINIMISE the SHIFTED GEOMETRIC MEAN
(shift 10s) of SOLVE TIME across 136 MIPLIB instances at 7200s single-thread,
optimality gap = 0 (must PROVE optimality). An unsolved instance counts at the
full 7200s; finishing one the champion could not is a big win. Positive %
improvement over the champion = faster. Trade freely if the TOTAL geomean drops.

DIFFICULTY-ADAPTIVITY (the key lesson from prior child-selection runs): the
stock rule (defer, 0) is ALREADY GOOD on most EASY instances and shallow
subtrees -- do NOT move them off it for no reason, or you make small trees
worse and lose solves. The win comes from switching the rule ONLY where
another rule genuinely shrinks a LARGE tree -- typically deeper nodes, stalled
dual bound, or specific instance structure. Use CONTINUOUS feature/state
signals to tell regimes apart; do NOT hard-code a narrow feature range that
fingerprints one instance (overfitting -- will not generalise).

Context fields (ChildSelContext c, read-only):
  INSTANCE STRUCTURE -- static:
    c.inst_num_col_log2   log2(1 + columns)
    c.inst_num_row_log2   log2(1 + rows)
    c.inst_int_ratio      integer vars / cols [0,1]
  LIVE SOLVE STATE:
    c.gap            (ub-lb)/max(1,|ub|) clamped [0,1]; 1.0 = no incumbent OR
                     huge gap (use c.has_primal to tell them apart).
    c.has_primal     true iff an incumbent has been found.
    c.tree_size_log2 log2(1 + nodes processed); 0 at root.
    c.at_root        true at the root node.
    c.dual_stall     fraction of nodes since last dual-bound improvement [0,1].
  NODE-LOCAL SIGNALS (the real child-selection levers):
    c.depth, c.depth_log2   current node depth (>=0) and log2(1+depth).
    c.frac           fractionality of the branching var [0,1); ~0.5 = most
                     ambiguous, near 0/1 = leans to a side.
    c.down_prio, c.up_prio  pseudocost avg-inferences on each child (+eps);
                     up/down asymmetry is the classic direction signal.
    c.down_node_lb, c.up_node_lb, c.cur_node_lb  estimated child / current
                     node lower bounds.
    c.root_dir       root-LP direction hint [-1,1]: >0 leans UP, <0 leans
                     DOWN, 0 if unavailable (mirrors kRootSol's signal).
    c.obj_sign       sign of the branching column's objective coeff (-1,0,+1).
    c.num_obs        pseudocost observation count; < 8 = unreliable estimate.

Hard constraints
  - Modify ONLY code inside the BLOCK H markers. Keep the markers, the
    include, the ChildSelContext struct, the namespace, and the function
    signature unchanged. Do NOT touch blocks A-G (they are frozen; changing
    them is out of scope and breaks attribution).
  - Return one of the integer ids above (others defer to stock). No external
    deps, no file I/O, no global mutable state.
  - Deterministic: same context -> same id. Only use ChildSelContext fields
    and <algorithm>/<cmath>. Referencing anything else fails to compile.
  - The policy runs in the HOT per-node path -- keep it O(1) and cheap.

Notes
  - All OTHER solver decisions stay at the frozen champion. You isolate the
    child-selection lever only.
  - A per-iteration SEARCH-BEHAVIOR feedback report is supplied; reason from
    it about WHICH instances changed and why.
\end{lstlisting}

\paragraph{Feedback digest (stage 4, with the values of the $M_4$
candidate).} The digest is instance-agnostic: it reports the candidate's
aggregate fitness components and search-behaviour statistics against the
fitness reference $\theta^{\mathrm{ref}}$, which the evaluator's wording
calls the ``baseline'' or ``stock'' arm (in stage~4 the unmodified solver).
\begin{lstlisting}
OBJECTIVE = SGM-TIME (the real MIPLIB metric; lower solve time = better; an unsolved
  instance counts at the time limit). Your shifted-geomean solve time was 1250.02s vs stock
  1315.22s (-4.96% -- negative means FASTER, which is GOOD). Make the geomean solve time
  smaller across instances; losing a solve is only bad insofar as it adds time_limit to the
  geomean, so trade freely as long as the TOTAL geomean drops. SECONDARY (small): on
  instances NEITHER you nor stock finishes, driving the DUAL BOUND toward the optimum FASTER
  than stock (a smaller dual integral, i.e. proving optimality quicker -- not just a small
  final gap reached late) earns a little; it points toward turning near-misses into real
  solves -- but this is minor; actually FINISHING instances is what moves the score.

SEARCH-BEHAVIOR (aggregate; your ONLY lever is the child-selection RULE -- which child to
  dive into FIRST):
  node_sgm_vs_baseline = 0.854 <- THE KEY SIGNAL. Geomean of (your nodes / baseline nodes)
    on commonly-solved instances. <1 = your child-first ordering pruned sooner and SHRANK
    the tree (good); >1 = your rule choices made the tree BIGGER (bad). Aim well below 1 --
    but it is only a real win if TOTAL solve TIME also dropped (see sgm above), not if
    per-node work grew.
  median_lp_iters_per_node = 145.4 (per-node LP work; child selection should barely move
    this -- a big swing means some rule triggers pathological LP re-solves on an instance).
  BACKGROUND ONLY (you do NOT control these -- they describe the base solver; use them to
    understand instance character, do NOT try to 'tune' them): strong-branching=3.8%,
    separation=8.8%, heuristics=11.0% of LP iters.
  HOW TO IMPROVE: if node_sgm >= 1 or sgm got slower, your non-default rules hurt more than
    they helped -- return rule 0 (kRootSol, the safe baseline) on the feature regions where
    they did not pay off, and keep a non-default rule ONLY where a structural argument says
    it shrinks the tree. You cannot see per-instance results.
\end{lstlisting}

\end{document}